%% file: arxiv.tex
\documentclass[10pt,letterpaper]{article}
\usepackage{arxiv}
\usepackage[T1]{fontenc}
\usepackage{amsmath,amssymb,graphicx,booktabs,tabularx,array,multirow}
\usepackage{caption}
\usepackage{xcolor,microtype,xurl}
\usepackage{placeins,float}
\usepackage{wrapfig}
\usepackage[numbers,sort&compress]{natbib}
\usepackage{fvextra}
\DefineVerbatimEnvironment{verbatim}{Verbatim}{breaklines,breakanywhere,breaksymbolleft={}}
\usepackage[hidelinks,pdfusetitle]{hyperref}

\newcolumntype{Y}{>{\raggedright\arraybackslash}X}
\newcommand{\Search}{\texttt{Search}}
\newcommand{\Crop}{\texttt{Crop\_view}}
\newcommand{\VLM}{Qwen3.5-9B}
\newenvironment{narrowfigure}[1]{\wrapfigure{R}{\dimexpr(\textwidth-\columnsep)/2\relax}}{\endwrapfigure}

\input{results/v4_table_macros}
\input{results/ten_subset_table_macros}

\title{Thinking with Whole Slide Images: Learning to Reason through Interactive Exploration}
\author{Jiuhan Zhou$^{1,*}$\quad Yanyan Huang$^{2,*}$\quad Peixiang Huang$^{2}$\quad
  Yongbing Zhang$^{3}$\quad Liang Wan$^{4}$\quad Lequan Yu$^{2,\dagger}$\\[5pt]
  $^{1}$Zhejiang University \qquad $^{2}$The University of Hong Kong\\[2pt]
  $^{3}$Harbin Institute of Technology \qquad $^{4}$Tianjin University\\[5pt]
  {\small $^{*}$Equal contribution. \qquad $^{\dagger}$Corresponding author
   (\href{mailto:lqyu@hku.hk}{\texttt{lqyu@hku.hk}}).}}
\hypersetup{pdfauthor={Jiuhan Zhou, Yanyan Huang, Peixiang Huang, Yongbing Zhang, Liang Wan, Lequan Yu}}
\date{}

\begin{document}
\fancyhead{}
\renewcommand{\headrulewidth}{0pt}
\raggedbottom
\maketitle
\input{sections/abstract}
\input{sections/introduction}
\input{sections/related_work}
\input{sections/problem_method}
\input{sections/learning}
\input{sections/experiments}

\input{sections/results}

\input{sections/discussion}

\FloatBarrier
\input{sections/llm_usage}
No experimental measurements were generated by LLMs.

\bibliographystyle{ieeenat_fullname}
\bibliography{references}

\clearpage
\appendix
\section*{Appendix}
\suppressfloats[t]
\input{sections/appendix}

\end{document}

%% file: results/ten_subset_table_macros.tex
\newcommand{\TenTableSetup}{\fontsize{9}{10.5}\selectfont
  \setlength{\tabcolsep}{1.4pt}\renewcommand{\arraystretch}{1.08}}
\newcommand{\TenHead}[1]{{\fontsize{8}{9}\selectfont\bfseries #1}}
\newcommand{\TenSubsetColumns}{& \TenHead{BRACS} & \TenHead{C16} & \TenHead{C17} & \TenHead{CPTAC}
  & \TenHead{GTEx$^\dagger$} & \TenHead{PANDA$^\dagger$}
  & \TenHead{TCGA$^\dagger$} & \TenHead{Expert$^\dagger$}
  & \TenHead{Slide$^\dagger$} & \TenHead{\shortstack{WQ}} &
}
\newcommand{\TenSubsetHeader}[1]{\toprule
  \multirow{2}{*}{\TenHead{#1}} & \multicolumn{6}{c}{\TenHead{OOD (WSI $\notin$ TCGA)}}
  & \multicolumn{4}{c}{\TenHead{IND (WSI $\in$ TCGA)}} & \multirow{2}{*}{\TenHead{Overall}}\\
  \cmidrule(lr){2-7}\cmidrule(lr){8-11}
  \TenSubsetColumns\\
  \midrule
}
\newcommand{\TenSubsetDeltaHeader}[1]{\toprule
  \multirow{2}{*}{\TenHead{#1}} & \multicolumn{6}{c}{\TenHead{OOD (WSI $\notin$ TCGA)}}
  & \multicolumn{4}{c}{\TenHead{IND (WSI $\in$ TCGA)}} & \multirow{2}{*}{\TenHead{Overall}} & \multirow{2}{*}{\TenHead{$\Delta$}}\\
  \cmidrule(lr){2-7}\cmidrule(lr){8-11}
  \TenSubsetColumns & \\
  \midrule
}
\newcommand{\TenSubsetNote}[1]{\par\vspace{2pt}\parbox{\textwidth}{\fontsize{8}{9.5}\selectfont\raggedright
  \textbf{$^\dagger$} Subsets of \textbf{MultiPathQA}.
  \textbf{C16/C17}: CAMELYON16/17; \textbf{Expert/Slide}: Expert-VQA/SlideBenchVQA;
  \textbf{WQ}: WSI-VQA choice subset. #1}}

\newcommand{\TenSubsetNativeRows}{SlideChat & 13.53 & 40.10 & 11.80 & 51.67 & 8.20 & 12.69 & 3.62 & 38.28 & \underline{68.53} & 50.87 & 27.88\\
WSI-LLaVA & 27.61 & 41.10 & 57.00 & 40.83 & 27.32 & 20.81 & 14.93 & 46.09 & 62.94 & 50.58 & 39.88\\
HistoSelect & 24.50 & 59.90 & \underline{63.60} & 50.42 & 8.20 & 11.68 & 10.86 & 40.63 & \textbf{70.05} & \textbf{60.47} & \underline{43.03}\\
PathAgent & 6.58 & 53.88 & 17.60 & 19.58 & 48.63 & 19.80 & 11.76 & 45.31 & 48.22 & 50.00 & 29.26\\
PathNavigate & 9.87 & 60.40 & 47.20 & 39.58 & 28.96 & 15.74 & 17.65 & 42.97 & 60.91 & 48.55 & 36.91\\
BEACON & 11.70 & 43.86 & 16.00 & 22.08 & \underline{54.10} & 13.71 & \underline{22.62} & 47.66 & 54.31 & 50.00 & 30.04\\
}

\newcommand{\TenSubsetFixedRows}{Lingshu-7B & 22.49 & \underline{72.18} & 31.00 & 41.25 & 25.14 & 22.84 & 8.14 & 26.56 & 28.43 & 50.00 & 35.05\\
MedGemma-1.5-4B & 17.55 & 65.41 & 62.00 & 38.33 & 17.49 & 27.41 & 1.81 & 30.47 & 30.96 & 45.64 & 37.42\\
Patho-R1-7B & \underline{29.25} & 64.41 & 58.20 & 47.92 & 10.93 & \underline{28.43} & 1.81 & 28.13 & 33.50 & 46.51 & 39.41\\
}

\newcommand{\TenSubsetHarnessRows}{Qwen2.5-VL-7B & 14.44 & 60.15 & 57.60 & 40.83 & 8.74 & 20.81 & 7.69 & 29.69 & 31.47 & 23.84 & 32.51\\
Qwen3-VL-8B & 23.58 & 49.37 & 47.00 & \underline{52.92} & 15.30 & 13.20 & 2.71 & \underline{50.00} & 46.19 & 37.50 & 34.91\\
Qwen3.5-9B & 23.40 & 70.43 & 61.20 & 33.33 & 42.62 & 20.30 & 20.81 & 45.31 & 46.19 & 39.83 & 42.12\\
}

\newcommand{\WholeSightRow}{\textbf{WholeSight (9B)} & \textbf{39.85} & \textbf{79.70} & \textbf{65.80} & \textbf{53.33} & \textbf{57.38} & \textbf{30.46} & \textbf{35.29} & \textbf{56.25} & 56.85 & \underline{52.33} & \textbf{54.13}\\
}

\newcommand{\TenSubsetTrainingCoreRows}{Qwen3.5-9B & 23.40 & 70.43 & 61.20 & 33.33 & 42.62 & 20.30 & 20.81 & 45.31 & 46.19 & 39.83 & 42.12\\
SFT & 28.52 & 70.43 & 63.00 & 41.25 & 49.18 & 17.77 & 21.72 & 51.56 & 49.24 & 44.48 & 45.33\\
RL, 104 steps & 35.47 & \textbf{81.70} & 41.80 & 47.92 & 48.09 & 26.90 & 14.03 & 53.13 & 54.31 & 49.71 & 46.08\\
RL, 192 steps & \textbf{40.95} & 79.20 & 65.00 & 42.08 & 47.54 & 27.41 & 23.53 & 53.13 & 55.33 & \textbf{52.62} & 51.32\\
\textbf{RL, 272 steps} & 39.85 & 79.70 & \textbf{65.80} & \textbf{53.33} & \textbf{57.38} & \textbf{30.46} & \textbf{35.29} & \textbf{56.25} & \textbf{56.85} & 52.33 & \textbf{54.13}\\
}

\newcommand{\TenSubsetEncoderRows}{\textbf{KEEP (default)} & \textbf{39.85} & \textbf{79.70} & \textbf{65.80} & 53.33 & 57.38 & \textbf{30.46} & \textbf{35.29} & 56.25 & 56.85 & \textbf{52.33} & \textbf{54.13} & \textbf{0.00}\\
PLIP & 25.41 & 79.20 & 63.60 & \textbf{54.58} & \textbf{58.47} & 26.90 & \textbf{35.29} & \textbf{65.63} & 58.38 & 50.87 & 51.29 & -2.84\\
CONCH & 27.24 & 77.94 & 64.20 & 47.92 & 55.19 & 27.41 & 30.32 & 54.69 & \textbf{61.42} & 49.13 & 50.00 & -4.13\\
}

\newcommand{\TenSubsetDetailedEvidenceDataRows}{Full candidate regions at 20$\times$ & 17.18 & 70.68 & 66.20 & 50.00 & 54.10 & 27.41 & 31.67 & \textbf{58.59} & 53.30 & 51.16 & 47.56 & -6.57\\
Crops at fixed centers & 35.10 & 76.19 & \textbf{66.80} & 50.83 & 52.46 & 27.41 & 14.03 & 50.00 & 53.30 & 51.74 & 50.07 & -4.06\\
\textbf{Adaptive inspection (ours)} & \textbf{39.85} & \textbf{79.70} & 65.80 & \textbf{53.33} & \textbf{57.38} & \textbf{30.46} & \textbf{35.29} & 56.25 & \textbf{56.85} & \textbf{52.33} & \textbf{54.13} & \textbf{0.00}\\
}

\newcommand{\TenSubsetToolBudgetDataRows}{1 (Search only) & 29.25 & 72.18 & \textbf{66.60} & 52.92 & \textbf{58.47} & 24.87 & 33.03 & \textbf{58.59} & 55.33 & 50.87 & 50.61 & -3.52\\
3 calls & 37.48 & 81.70 & 65.80 & 52.50 & 54.10 & 28.43 & 32.13 & 57.81 & 55.33 & 49.71 & 52.98 & -1.15\\
6 calls & \textbf{42.41} & 80.70 & \textbf{66.60} & 52.08 & 56.83 & \textbf{32.99} & \textbf{36.20} & 57.03 & 56.85 & 46.80 & \textbf{54.36} & \textbf{+0.23}\\
8 calls & 40.40 & \textbf{85.21} & 66.20 & 52.92 & 55.19 & 31.47 & 33.48 & 53.91 & \textbf{58.38} & 47.67 & 54.26 & +0.13\\
\textbf{Default} & 39.85 & 79.70 & 65.80 & \textbf{53.33} & 57.38 & 30.46 & 35.29 & 56.25 & 56.85 & \textbf{52.33} & 54.13 & 0.00\\
}

\newcommand{\TenSubsetCoarseViewDataRows}{3 views & 35.10 & \textbf{82.21} & 65.00 & \textbf{54.58} & 46.45 & 28.93 & 23.53 & \textbf{59.38} & \textbf{57.87} & 51.16 & 51.96 & -2.17\\
\textbf{5 views} & \textbf{39.85} & 79.70 & 65.80 & 53.33 & \textbf{57.38} & \textbf{30.46} & 35.29 & 56.25 & 56.85 & \textbf{52.33} & \textbf{54.13} & \textbf{0.00}\\
8 views & 39.12 & 74.94 & \textbf{69.00} & 50.42 & 56.83 & 28.43 & \textbf{35.75} & 58.59 & 57.36 & 50.29 & 53.42 & -0.71\\
}

\newcommand{\TenSubsetVisualHistoryDataRows}{Latest 4 images & 39.31 & 80.20 & 66.40 & 51.67 & 55.19 & 25.89 & 32.13 & 53.13 & 56.85 & 50.87 & 53.08 & -1.05\\
Latest 6 images & 40.04 & 79.45 & \textbf{67.40} & 51.67 & \textbf{57.92} & 29.44 & 34.84 & \textbf{58.59} & 56.35 & 48.55 & 53.82 & -0.31\\
Latest 10 images & \textbf{41.32} & \textbf{82.96} & 66.40 & 52.92 & 54.10 & 26.90 & \textbf{37.10} & 55.47 & \textbf{58.38} & 49.42 & \textbf{54.33} & \textbf{+0.20}\\
\textbf{Full history} & 39.85 & 79.70 & 65.80 & \textbf{53.33} & 57.38 & \textbf{30.46} & 35.29 & 56.25 & 56.85 & \textbf{52.33} & 54.13 & 0.00\\
}

\newcommand{\TenSubsetToolBudgetRows}{\multicolumn{13}{@{}l}{\emph{WholeSight: maximum tool calls}}\\
\TenSubsetToolBudgetDataRows
}
\newcommand{\TenSubsetCoarseViewRows}{\multicolumn{13}{@{}l}{\emph{Coarse views}}\\
\TenSubsetCoarseViewDataRows
}
\newcommand{\TenSubsetVisualHistoryRows}{\multicolumn{13}{@{}l}{\emph{Visual history}}\\
\TenSubsetVisualHistoryDataRows
}

\newcommand{\TenSubsetTrainingControlRows}{Original Qwen3.5-9B; Search only & 21.21 & 57.14 & 60.60 & 42.50 & 50.27 & 21.32 & 21.72 & 39.84 & 47.72 & 42.73 & 41.37\\
Qwen3.5 prefix + WholeSight answer & 29.25 & 75.44 & 58.80 & 46.25 & 54.64 & 24.87 & 30.77 & 53.13 & 49.75 & 48.55 & 47.90\\
}

%% file: sections/abstract.tex
\begin{abstract}
Reasoning over gigapixel whole-slide images (WSIs) requires acquiring diagnostic evidence across spatial locations and magnifications, while using each observation to decide what to inspect next.
Existing WSI multimodal systems rely largely on fixed slide representations, predefined inspection workflows, or separate navigation modules, leaving evidence acquisition outside the learned reasoning policy.
We introduce \textbf{WholeSight}, a framework that turns gigapixel WSIs into interactive training environments, enabling a single multimodal agent to learn evidence acquisition and reasoning jointly.
Its spatially grounded, two-level interface supports question-guided regional search and observation-conditioned local inspection at higher magnification.
The same environment supports supervised fine-tuning on tool-use trajectories followed by online reinforcement learning through the agent's own interactions, using task feedback without manually annotated regions.
Across 2,956 questions spanning ten evaluation settings, WholeSight achieves 54.13\% overall accuracy, outperforming the strongest evaluated WSI system of comparable scale by 11.10 percentage points.
Adaptive inspection outperforms advance-planned inspection by 6.06 points, and the learned policy improves over its original backbone across every evaluation, including slides from outside the TCGA training cohort.
\par\noindent Code: \url{https://github.com/HCOOH46/WholeSight}.
\end{abstract}

%% file: sections/introduction.tex
\section{Introduction}
\label{sec:introduction}

A pathology whole slide image (WSI) can contain billions of pixels, while diagnostically relevant evidence may
occupy only sparse regions across the slide.
Low magnification reveals tissue architecture, whereas high magnification exposes cellular and morphological
detail.
Answering a question may therefore require integrating evidence from multiple spatially separated regions at
different scales.
Reasoning over a WSI involves not only interpreting visual evidence, but also deciding how to acquire it.
The model must determine where to look, what to inspect at higher magnification, and how each new observation
should guide subsequent reasoning.
Recent WSI agents~\citep{pathagent,pathnavigate} and benchmarks~\citep{pathagentbench} increasingly require
models to locate relevant regions, inspect them at appropriate magnification, and reason over the resulting
observations.

\begin{narrowfigure}{t}
\centering
\includegraphics[width=\linewidth,height=0.74\textheight,keepaspectratio]{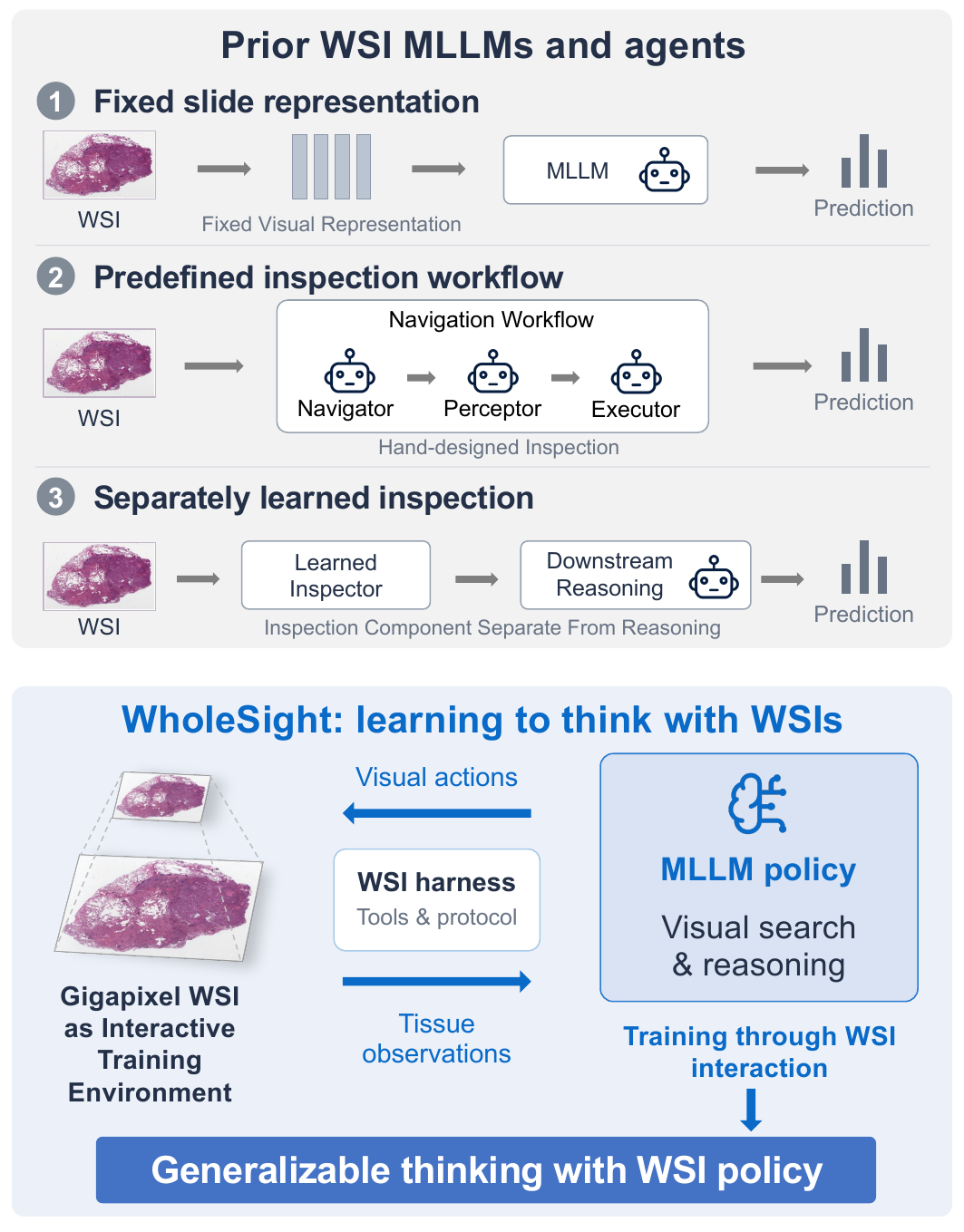}
\caption{\textbf{Learning to acquire evidence and reason through WSI interaction.}
(a) Prior systems use fixed representations, predefined inspection workflows, or separate inspection modules.
(b) WholeSight trains one policy for evidence acquisition and reasoning.
The environment includes the WSI and its harness, which executes visual requests and returns observations
for teacher trajectory collection and online policy learning.}
\label{fig:idea}
\end{narrowfigure}

Slide level and patch level foundation models~\citep{hipt,provgigapath,titan} organize gigapixel information into representations suitable for downstream reasoning, while slide level multimodal large language models (MLLMs)~\citep{slidechat,wsillava} connect these representations to language.
However, relying on fixed representations restricts the model to passively consuming compressed slide level information without a way to acquire additional visual evidence when needed.
To move beyond static representations, interactive WSI agents~\citep{giant,pathagent,pathnavigate} acquire additional tissue observations through predefined inspection workflows at inference time, while other approaches~\citep{adaptivepath,histoselect} use inspection or navigation components to select evidence for downstream MLLM reasoning.
These approaches have advanced WSI understanding and active inspection, but evidence acquisition is often governed by inference-time procedures or separate components.
The resulting observations may lack the evidence needed at the current reasoning step,
and the agent is not trained through complete WSI interactions to recognize and correct such mismatches.

This motivates learning evidence acquisition and reasoning within a unified multimodal policy through interaction with WSIs,
since decisions about what to inspect next depend on the evolving hypotheses and uncertainties
formed while interpreting previous observations.
Learning such a policy is challenging since WSI question-answer supervision does not specify which tissue regions support an answer or how they should be inspected.
Recent advances in visual policy learning~\citep{deepeyes,deepeyesv2,medvr} suggest that visual inspection decisions can be optimized through interaction and task feedback.
However, extending this learning paradigm to gigapixel WSIs requires an environment that supports repeated, multiscale tissue observations within a limited visual context.

We introduce \textbf{WholeSight}, a framework that turns gigapixel WSIs into interactive training environments for learning evidence acquisition and reasoning with a single MLLM policy (Figure~\ref{fig:idea}).
Rather than relying on a prescribed sequence of tissue observations, the policy requests visual evidence, interprets it within the accumulated context, and decides what to inspect next or when to answer.
Each visual action determines the evidence available for subsequent reasoning, allowing inspection decisions to depend on newly acquired observations.
We refer to this process as \emph{thinking with WSIs}, in which evidence acquisition and reasoning are integrated within a learned interaction policy~\citep{deepeyes,openthinkimg,pixelreasoner}.

To make this interaction executable at gigapixel scale, we develop a spatially grounded, two-level WSI environment.
A whole slide cannot be supplied at diagnostic resolution within an MLLM's visual context: downsampling obscures cellular detail, while enumerating all tissue patches would require prohibitively long visual sequences during training.
The environment therefore provides selective access to tissue architecture and fine morphological detail through two visual actions.
For regional search, the policy generates pathology keywords conditioned on the question and calls \Search{}, which retrieves $5\times$ coarse views of candidate tissue regions using similarity with pretrained pathology features.
For local inspection, the policy selects locations within these views and calls \Crop{} to obtain spatially linked observations at $20\times$ magnification.
Each returned image updates the visual context, allowing subsequent inspection and reasoning to build on the evidence already acquired.
Crucially, the same environment supports both teacher trajectory collection and online policy learning.
Supervised fine-tuning initializes the agent from complete tool-use trajectories, followed by reinforcement learning through the policy's own WSI interactions using task feedback, without requiring manually annotated diagnostic regions.
In this way, the environment makes evidence acquisition part of the learned reasoning process while avoiding exhaustive visual access to gigapixel whole slide images.

We evaluate the resulting 9B WholeSight agent on 2,956 questions across ten settings spanning recognition, diagnosis,
grading, metastasis assessment, and detailed pathology questions.
WholeSight ranks first in eight of the ten evaluations and exceeds the strongest evaluated WSI system of
comparable scale by 11.10 percentage points overall.
Under the same visual interface, it improves over the original Qwen3.5-9B backbone by 12.01 points, with gains
of 11.86 points on slides from outside The Cancer Genome Atlas (TCGA)~\citep{tcga} and 12.36 points on TCGA slides.
The policy learned through WSI interaction generalizes across the tested tasks and slide sources.
Adapting subsequent inspections to newly acquired views also outperforms planning all inspections in advance by 6.06 points, highlighting the value of coupling evidence
acquisition with ongoing reasoning across tasks and slide sources.

%% file: sections/related_work.tex
\section{Related Work}
\label{sec:related}
\paragraph{Pathology representations and multimodal reasoning models.}
Multiple-instance learning (MIL) models with attention~\citep{abmil}, CLAM~\citep{clam}, and TransMIL~\citep{transmil} learn to aggregate tissue instances; HIPT~\citep{hipt} and Prov-GigaPath~\citep{provgigapath} organize information hierarchically and across whole slides.
UNI~\citep{uni} and Virchow~\citep{virchow} provide pathology feature encoders, while PLIP~\citep{plip}, CONCH~\citep{conch}, KEEP~\citep{keep}, and TITAN~\citep{titan} connect visual representations to language.
Quilt-1M~\citep{quilt1m} provides paired pathology images and text.
Assistants trained to follow instructions, including Quilt-LLaVA~\citep{quiltllava} and PathChat~\citep{pathchat}, support interpreting tissue in language.
SlideChat~\citep{slidechat} and WSI-LLaVA~\citep{wsillava} extend multimodal modeling to whole slides.
At the patch level, Patho-R1~\citep{pathor1}, PathReasoner-R1~\citep{pathreasoner}, and PathScale-R1~\citep{pathscale} receive additional training in pathology reasoning while operating on supplied images through visual encoders for general use.
They take small patch images as input rather than slide level features.

\paragraph{WSI access and agentic reasoning.}
GIANT~\citep{giant}, PathAgent~\citep{pathagent}, and PathNavigate~\citep{pathnavigate} organize iterative WSI exploration through interaction workflows.
SlideSeek~\citep{pathchatplus} uses multiple agents for hierarchical diagnostic reasoning over whole slides, while BEACON~\citep{beacon} selects evidence by expected information gain under competing diagnostic hypotheses.
HistoSelect~\citep{histoselect} selects tissue according to the task.
CPathAgent~\citep{cpathagent} trains staged multiscale pathology analysis; Pathology-CoT~\citep{pathologycot} learns from expert viewing behavior; AdaptivePath~\citep{adaptivepath} trains a Navigator while downstream interpretation and deliberation remain separate.

\paragraph{Visual policy learning with tools.}
ReAct~\citep{react} and Toolformer~\citep{toolformer} connect language generation to executable actions, and Search-R1~\citep{searchr1} and ReTool~\citep{retool} optimize tool use with execution feedback.
V*~\citep{vstar} and Visual Sketchpad~\citep{visualsketchpad} develop visual search and visual computation interfaces.
DeepEyes~\citep{deepeyes}, Pixel Reasoner~\citep{pixelreasoner}, OpenThinkIMG~\citep{openthinkimg}, and Visual-ARFT~\citep{visualarft} train visual reasoning policies that invoke image operations during reasoning; DeepEyesV2~\citep{deepeyesv2} extends this setting to adaptive use of image operations, code execution, and web search within one multimodal reasoning loop.
In medical imaging, MedVR~\citep{medvr} trains an end-to-end agentic visual reasoning policy with image manipulation tools, while MedVistaGym~\citep{medvistagym} studies training with tools across medical image tasks.
WholeSight extends this form of visual policy learning to gigapixel WSIs through a two-level environment, enabling one MLLM to learn evidence acquisition and pathology reasoning from WSI interactions.

%% file: sections/problem_method.tex
\section{Methodology}
\label{sec:method}
\label{sec:environment}
\label{sec:learning}

\subsection{WSI as an interactive training environment}
The WSI supplies the tissue images, while its harness executes visual requests,
maintains interaction state, and returns observations.
Together they form the WSI training environment.
Access is organized into regional search over the full slide
and local inspection within the returned views.
Regional search selects coarse tissue views using patch features computed once per slide and reused across rollouts.
Local inspection reads diagnostic detail at requested locations.
The harness retains each view's slide coordinates for supporting later requests.

The teacher and the policy being trained use these actions to acquire further evidence
as reasoning proceeds, producing complete interaction trajectories.

Let $S$ denote a WSI and $q$ a pathology question. At interaction step $t$ the policy receives the question, the observations acquired so far, and the preceding model turns,
\begin{equation}
 c_t=\mathcal C_{\rho}(q,y_{<t},o_{\leq t}),\qquad
 (r_t,a_t)\sim\pi_\theta(\cdot\mid c_t),
 \label{eq:policy}
\end{equation}
where each preceding turn is $y_j=(r_j,a_j)$, $r_t$ is generated reasoning, and $a_t$ is either a visual request or a terminal answer. The context function $\mathcal C_{\rho}$ determines which acquired images are available to the model. A visual request is executed against the slide,
\begin{equation}
 (s_{t+1},o_{t+1})=\mathcal E(S,s_t,a_t),
 \label{eq:environment}
\end{equation}
where $s_t$ denotes the current interaction state.
The harness implements the environment transition $\mathcal E$ by executing $a_t$ on the slide
and returning the tissue observation $o_{t+1}$.

The action at step $t$ determines the tissue observation at step $t+1$, which the policy uses for its next reasoning step and visual request. During reinforcement learning (RL), the policy generates trajectories through these interactions and is updated by rewards from their task outcomes.

\begin{figure*}[t]
\centering
\includegraphics[width=\textwidth]{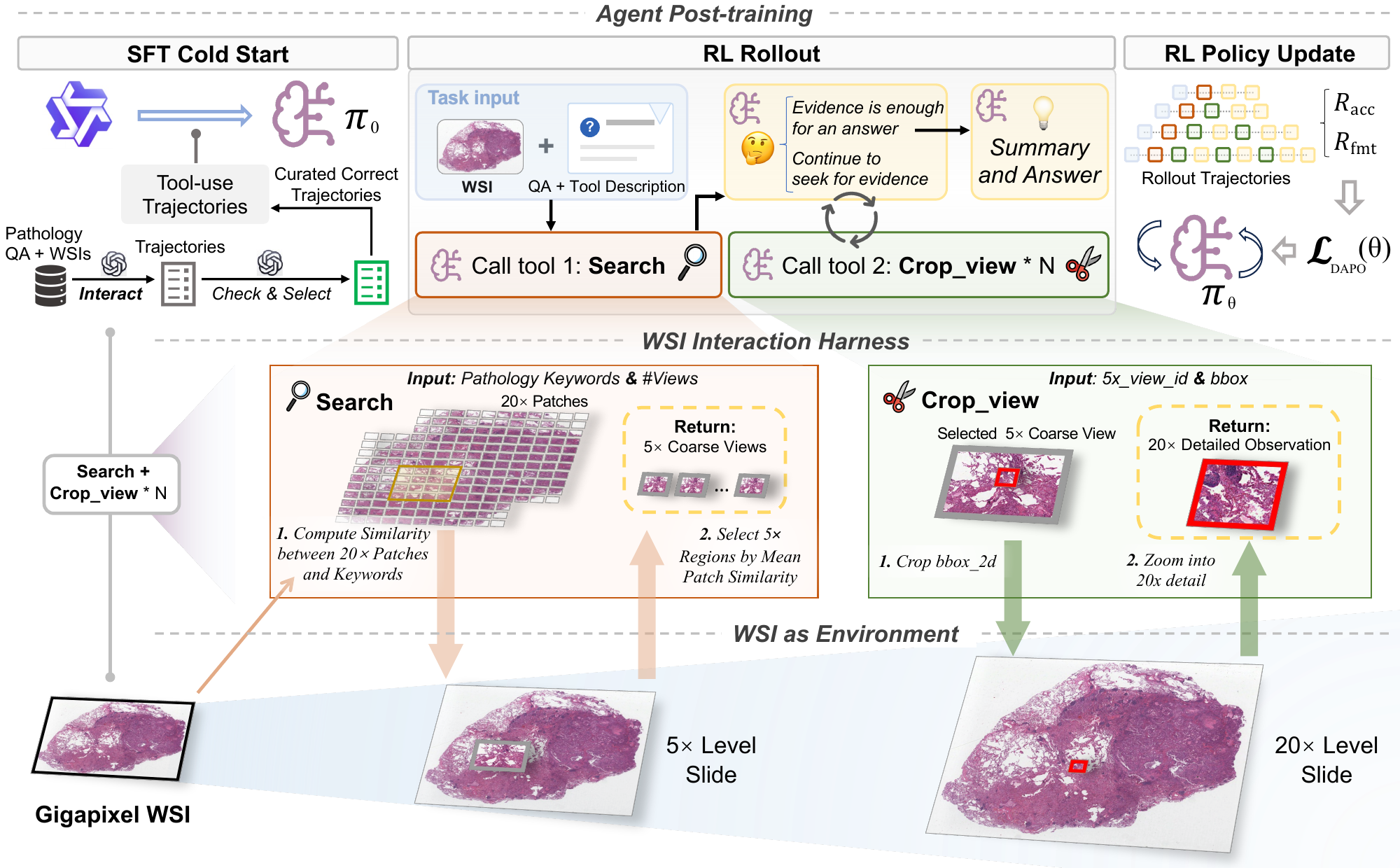}
\caption{\textbf{Training a WSI agent through interaction with a two-level environment.}
The WSI and its harness jointly form the interaction environment; the harness executes the policy's \Search{} and \Crop{} requests. \Search{} returns $5\times$ coarse views and \Crop{} returns $20\times$ detailed observations from selected local areas. These actions support teacher trajectory collection and online policy learning by letting the policy search with keywords it generates and choose local inspections from the returned observations.}
\label{fig:method}
\end{figure*}

\subsection{Multiscale evidence acquisition}
The harness exposes the two visual actions used to interact with each WSI (Figure~\ref{fig:method}). \Search{} implements regional search, which takes pathology keywords generated by the policy and the requested number of views. The WSI harness selects and ranks candidate regions by similarity between keywords and $20\times$ patches in each region, then returns one $5\times$ coarse view of each selected region. The similarity computation backend of \Search{} remains fixed during training, and the policy learns to formulate \Search{} requests and act on the returned observations. The policy compares tissue architecture across these views and selects a coarse view identifier and a local bounding box for \Crop{}, which provides an interface for local inspection. Each coarse view is rendered as a $1024\times1024$ image and is linked to its location in the original slide. The policy specifies a box in this view's pixel coordinates. The WSI harness maps the box back to the slide pyramid, reads the corresponding tissue at $20\times$, and records the effective region after any size or boundary adjustment. The parent view and box accompany the returned observation, allowing later turns to relate local morphology to the surrounding tissue.
Details of tool implementation and interface are given in Supplementary Sections~\ref{app:interface} and~\ref{app:prompts}.

In the default environment, each episode starts with one \Search{} action and can contain zero or more \Crop{} actions before the terminal answer. A local inspection can revisit another location within the same coarse view or move to a different coarse view. After each successful action the new image enters the next model turn. The policy can then request another detailed observation or decide to emit the terminal answer.

By default, we retain all images returned in the context of both training and evaluation. Each successful \Crop{} appends a detailed observation to the visual history. Later turns can compare the original coarse views with earlier collected observations. The action history and returned images preserve their temporal order with the model reasoning.

%% file: sections/learning.tex
\subsection{Policy learning in the WSI environment}
We initialize the WholeSight policy $\pi_\theta$ from \VLM{}. The WSI environment supports both teacher trajectory collection and online rollouts from the policy being trained. For the supervised fine-tuning (SFT) cold start, a teacher MLLM generates complete tool-use trajectories through \Search{} and \Crop{}, preserving reasoning, executed actions, returned observations, and the terminal answer in their original order. We sample 55,000 trajectories from PathGen-Instruct and WSI-Bench, covering 5,000 WSIs from the TCGA cohort, and retain 24,200 after executability and answer checks and text-based quality review. Each retained interaction forms one multimodal training sequence~\citep{llava}. Collection and filtering of SFT trajectories and the training objective are detailed in Supplementary Section~\ref{app:data}.

Starting from SFT, the same policy generates online RL rollouts through its own \Search{} and \Crop{} requests. Each returned image enters the context before the next decision, so the policy learns from visual evidence acquired by its own actions. Optimization covers search requests, local inspection, reasoning over observations, stopping, and final answering. We use 5,000 close-ended question--answer pairs associated with 3,000 WSIs included in the SFT datasets. Each trajectory $\tau$ receives
\begin{equation}
 R(\tau)=R_{\mathrm{acc}}(\tau)+R_{\mathrm{fmt}}(\tau),
 \label{eq:rl-reward}
\end{equation}
where $R_{\mathrm{acc}}$ measures final answer correctness and $R_{\mathrm{fmt}}$ combines protocol compliance with penalties for invalid actions. Policy training uses no manually annotated diagnostic regions. Eight sampled rollouts per question form a group. Rewards are normalized within the group, and the resulting trajectory advantage is applied to assistant spans using clipped policy optimization in the style of DAPO~\citep{dapo}. Further training details are given in Supplementary Section~\ref{app:optimization}.

%% file: sections/experiments.tex
\section{Experimental Setting}
\label{sec:experiments}

\begin{table*}[!tp]
\centering
\caption{\textbf{Performance across slide sources and tasks.} Accuracy (\%).}
\label{tab:ten-subset}
\begingroup
\TenTableSetup
\begin{tabular*}{\textwidth}{@{\extracolsep{\fill}}>{\raggedright\arraybackslash}m{91pt}*{11}{r}@{}}
\TenSubsetHeader{System}
\multicolumn{12}{@{}l}{\emph{WSI systems with their original procedures}}\\
\TenSubsetNativeRows
\midrule
\multicolumn{12}{@{}l}{\emph{Medical MLLMs with fixed regional images}}\\
\TenSubsetFixedRows
\midrule
\multicolumn{12}{@{}l}{\emph{General MLLMs with the WholeSight interface}}\\
\TenSubsetHarnessRows
\midrule
\WholeSightRow
\bottomrule
\end{tabular*}
\TenSubsetNote{Bold and underlining mark the best and second best accuracies in each column; ties share a rank. Visual inputs and inference procedures are described in Section~\ref{sec:experiments}.}
\endgroup
\end{table*}

\paragraph{Tasks and slide sources.}
We evaluate WholeSight on 2,956 questions covering tissue recognition, metastasis assessment, grading, diagnosis, and detailed pathology questions.
Training uses TCGA~\citep{tcga} slides paired with questions from PathGen-Instruct~\citep{pathgen} and WSI-Bench~\citep{wsillava}.
We group the test data by slide origin.
BRACS~\citep{bracs}, CAMELYON16~\citep{camelyon}, CAMELYON17~\citep{camelyon17}, the Clinical Proteomic Tumor Analysis Consortium (CPTAC) cohort~\citep{slidechat}, the Genotype-Tissue Expression (GTEx) project~\citep{gtex}, and PANDA~\citep{panda} contribute 2,066 questions on slides from outside TCGA (OOD).
Four visual question answering (VQA) collections on TCGA slides---MultiPathQA-TCGA~\citep{giant}, Expert-VQA~\citep{giant}, SlideBenchVQA~\citep{giant}, and WSI-VQA~\citep{wsi_vqa}---contribute 890 questions (IND).
Each dataset or benchmark component is reported separately.
The MultiPathQA~\citep{giant} markers in the tables identify benchmark membership independently of this source grouping.
Question counts and task definitions are given in Supplementary Section~\ref{app:counts}.
All of the questions and WSI slides belonging to patients represented in the training dataset are excluded from evaluation.

\paragraph{Compared models.}
SlideChat~\citep{slidechat}, WSI-LLaVA~\citep{wsillava}, HistoSelect~\citep{histoselect}, PathAgent~\citep{pathagent}, and PathNavigate~\citep{pathnavigate} use their original WSI inputs and inference procedures. We also evaluate BEACON~\citep{beacon} using its original inference configuration. Lingshu-7B, MedGemma-1.5-4B-it, and Patho-R1-7B receive fixed visual evidence. For these models, Qwen3.5 generates pathology keywords to retrieve five candidate regions. Each region is read at $20\times$ over the entire $5\times$ coarse view, and each medical MLLM answers in one pass from these images. Qwen2.5-VL-7B, Qwen3-VL-8B, and the original Qwen3.5-9B model~\citep{qwen35} use the same \Search{}/\Crop{} interface as WholeSight. Their backbones are comparably sized. Baseline inputs and answer handling are detailed in Supplementary Section~\ref{app:counts}.

\begin{narrowfigure}{!b}
\centering
\includegraphics[width=\linewidth]{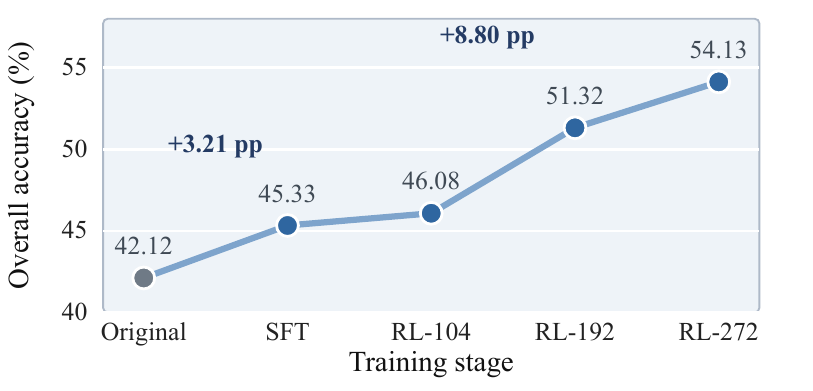}
\caption{Accuracy during training, with SFT and RL gains marked.}
\label{fig:interaction-training}
\end{narrowfigure}

\paragraph{Training and interaction comparisons.}
We compare the original Qwen3.5-9B model, SFT, and online RL on the same questions using the same WSI harness.
WholeSight uses the final RL checkpoint at step 272; default evaluation retains the training protocol, episode bounds, and full visual history.
Table~\ref{tab:training-attribution} examines answering from fixed versus self-generated histories and the benefit of local inspection; Table~\ref{tab:advance-planning} compares separately trained advance-planning and adaptive policies.
Inference controls vary local observations (Table~\ref{tab:local-evidence}), call limits, candidate counts, and image history (Table~\ref{tab:interaction-budget-context}) while keeping WholeSight fixed, without retraining.
Retrieval encoder comparisons and query controls are reported in Supplementary Sections~\ref{app:interface} and~\ref{app:additional-controls}, respectively.

\begin{table*}[!tp]
\centering
\caption{\textbf{Interaction training across evaluations.} Accuracy (\%) under the same WSI interface.}
\label{tab:training-lineage}
\begingroup
\TenTableSetup
\begin{tabular*}{\textwidth}{@{\extracolsep{\fill}}>{\raggedright\arraybackslash}m{65pt}*{11}{r}@{}}
\TenSubsetHeader{Training}
\TenSubsetTrainingCoreRows
\bottomrule
\end{tabular*}
\TenSubsetNote{RL checkpoints continue from SFT at step 378. Bold values mark each column's maximum; the bold row label identifies the final WholeSight checkpoint.}
\endgroup
\end{table*}

\input{results/training_attribution_table}

\input{results/advance_planning_table}

%% file: results/training_attribution_table.tex
\begin{table}[!t]
\centering
\caption{\textbf{Answering and evidence acquisition after training.} Overall accuracy (\%).}
\label{tab:training-attribution}
\begingroup
\fontsize{8}{9.4}\selectfont
\setlength{\tabcolsep}{3pt}
\renewcommand{\arraystretch}{1.08}
\begin{tabular*}{\columnwidth}{@{\extracolsep{\fill}}llr@{}}
\toprule
\multicolumn{3}{@{}l}{\textbf{(a) Fixed versus self-generated history}}\\
\textbf{History from} & \textbf{Answered by} & \textbf{Overall}\\
\midrule
Qwen3.5-9B & Qwen3.5-9B & 42.12\\
Qwen3.5-9B & WholeSight & 47.90\\
\textbf{WholeSight} & WholeSight & \textbf{54.13}\\
\bottomrule
\end{tabular*}
\par\vspace{4pt}
\begin{tabular*}{\columnwidth}{@{\extracolsep{\fill}}lrrr@{}}
\toprule
\multicolumn{4}{@{}l}{\textbf{(b) Benefit from local inspection after training}}\\
\textbf{Model} & \shortstack{\textbf{Search} \textbf{only}} & \shortstack{\textbf{Search +} \textbf{Crop\_view}} & \textbf{Gain (pp)}\\
\midrule
Qwen3.5-9B & 41.37 & 42.12 & +0.75\\
\textbf{WholeSight} & \textbf{50.61} & \textbf{54.13} & \textbf{+3.52}\\
\bottomrule
\end{tabular*}
\par\vspace{2pt}
\parbox{\columnwidth}{\fontsize{8}{9.5}\selectfont\raggedright
In (a), the middle row passes Qwen3.5's reasoning prefix and acquired observations to WholeSight for the terminal answer, without further inspection. Bold values mark column maxima within each panel.}
\endgroup
\end{table}

%% file: results/advance_planning_table.tex
\begin{table*}[!tp]
\centering
\caption{\textbf{Advance planning versus adaptive inspection.} Accuracy (\%). All policies are trained separately. Advance planning selects every local inspection before reading any detailed observations. Adaptive inspection uses returned observations to choose subsequent inspections.}
\label{tab:advance-planning}
\begingroup
\TenTableSetup
\fontsize{8}{9.4}\selectfont
\begin{tabular*}{\textwidth}{@{\extracolsep{\fill}}>{\raggedright\arraybackslash}m{104pt}*{11}{r}@{}}
\toprule
\multirow{2}{*}{\TenHead{Initial views}} & \multicolumn{6}{c}{\TenHead{OOD (WSI $\notin$ TCGA)}} & \multicolumn{4}{c}{\TenHead{IND (WSI $\in$ TCGA)}} & \multirow{2}{*}{\TenHead{Overall}}\\
\cmidrule(lr){2-7}\cmidrule(lr){8-11}
& \TenHead{BRACS} & \TenHead{C16} & \TenHead{C17} & \TenHead{CPTAC} & \TenHead{GTEx$^\dagger$} & \TenHead{PANDA$^\dagger$} & \TenHead{TCGA$^\dagger$} & \TenHead{Expert$^\dagger$} & \TenHead{Slide$^\dagger$} & \TenHead{WQ} & \\
\midrule
\multicolumn{12}{@{}l}{\emph{Advance planning}}\\
Thumbnail & 25.59 & 67.17 & 58.60 & 45.42 & 45.90 & 20.30 & 25.34 & 55.47 & 45.18 & 50.29 & 44.76\\
$5\times$ views & 33.09 & 74.69 & 62.80 & 35.00 & 49.18 & 28.43 & 23.53 & 53.91 & 55.33 & 48.84 & 48.07\\
\midrule
\multicolumn{12}{@{}l}{\emph{Adaptive inspection}}\\
Thumbnail & 35.28 & 71.93 & 43.60 & 50.42 & 46.45 & 27.41 & 31.67 & 49.22 & 52.28 & 52.03 & 46.45\\
\textbf{$5\times$ views (WholeSight)} & \textbf{39.85} & \textbf{79.70} & \textbf{65.80} & \textbf{53.33} & \textbf{57.38} & \textbf{30.46} & \textbf{35.29} & \textbf{56.25} & \textbf{56.85} & \textbf{52.33} & \textbf{54.13}\\
\bottomrule
\end{tabular*}
\TenSubsetNote{Bold values mark column maxima.}
\endgroup
\end{table*}

%% file: sections/results.tex
\section{Results and Analysis}
\label{sec:results}
\subsection{Performance across slide sources and tasks}

The WholeSight agent achieves 54.13\% overall accuracy, exceeding HistoSelect, the strongest evaluated WSI system of comparable scale, by 11.10 percentage points (Table~\ref{tab:ten-subset}).
It ranks first in eight of ten evaluations and second on WSI-VQA; HistoSelect leads SlideBenchVQA and WSI-VQA.
With the same \Search{}/\Crop{} interface, WholeSight improves the original \VLM{} backbone from 42.12\% to 54.13\%, a gain of 12.01 points.

\paragraph{Generalization across slide sources.}
The same WholeSight weights and \Search{}/\Crop{} interface are used for every test collection, without source-specific fine-tuning.
Relative to the original backbone, accuracy on slides from outside TCGA rises from 44.19\% to 56.05\%; on TCGA slides, it rises from 37.30\% to 49.66\%.
The same policy generalizes across both groups of test WSIs, with gains of 11.86 and 12.36 points.
Feature-space differences between the external cohorts and TCGA training slides are examined in Supplementary Section~\ref{app:counts}.

\subsection{Learning through WSI interaction}

With the backbone architecture, WSI harness, and test questions fixed, overall accuracy rises from 42.12\% for the original model to 45.33\% after SFT and 54.13\% after online RL (Figure~\ref{fig:interaction-training}).
SFT initializes executable interaction, but its task gains are uneven. CAMELYON16 remains at its original accuracy and PANDA declines, while CPTAC and GTEx improve.
The final RL policy exceeds SFT in all ten evaluations (Table~\ref{tab:training-lineage}).
Overall accuracy increases across the three evaluated RL checkpoints.
Starting from SFT, online RL raises accuracy by a further 8.80 points as the policy learns through its own WSI interactions and task feedback.

\paragraph{Fixed versus self-generated history.}
When answering from Qwen3.5's reasoning prefix and acquired observations, WholeSight reaches 47.90\%, compared with 42.12\% for the original model (Table~\ref{tab:training-attribution}a).
The recorded observations and preceding reasoning stay fixed while WholeSight generates the terminal answer, without requesting another image.
Allowing WholeSight to generate its own interaction trajectory raises accuracy by a further 6.23 points to 54.13\%.
The trained policy benefits both from improved use of an existing context and from the observations and intervening reasoning in its own trajectory.

\paragraph{Use of local inspection after training.}
The policy trained with \Search{} and \Crop{} retains a 9.24-point improvement over the original backbone when both models are restricted to \Search{} at evaluation.
Adding \Crop{} to \Search{} raises the original model's accuracy from 41.37\% to 42.12\%, a gain of 0.75 points.
For WholeSight, the same comparison raises accuracy from 50.61\% to 54.13\%, a gain of 3.52 points (Table~\ref{tab:training-attribution}b).
The larger benefit after training is consistent with learning to acquire and use local evidence more effectively.
The case-level rate of at least one crop overlapping an annotated region also increases in all evaluated subsets that provide such regions (Supplementary Section~\ref{app:additional-controls}).

\subsection{Observation-dependent inspection}
\label{sec:advance-planning}

\begin{figure*}[!t]
\centering
\includegraphics[width=0.94\linewidth]{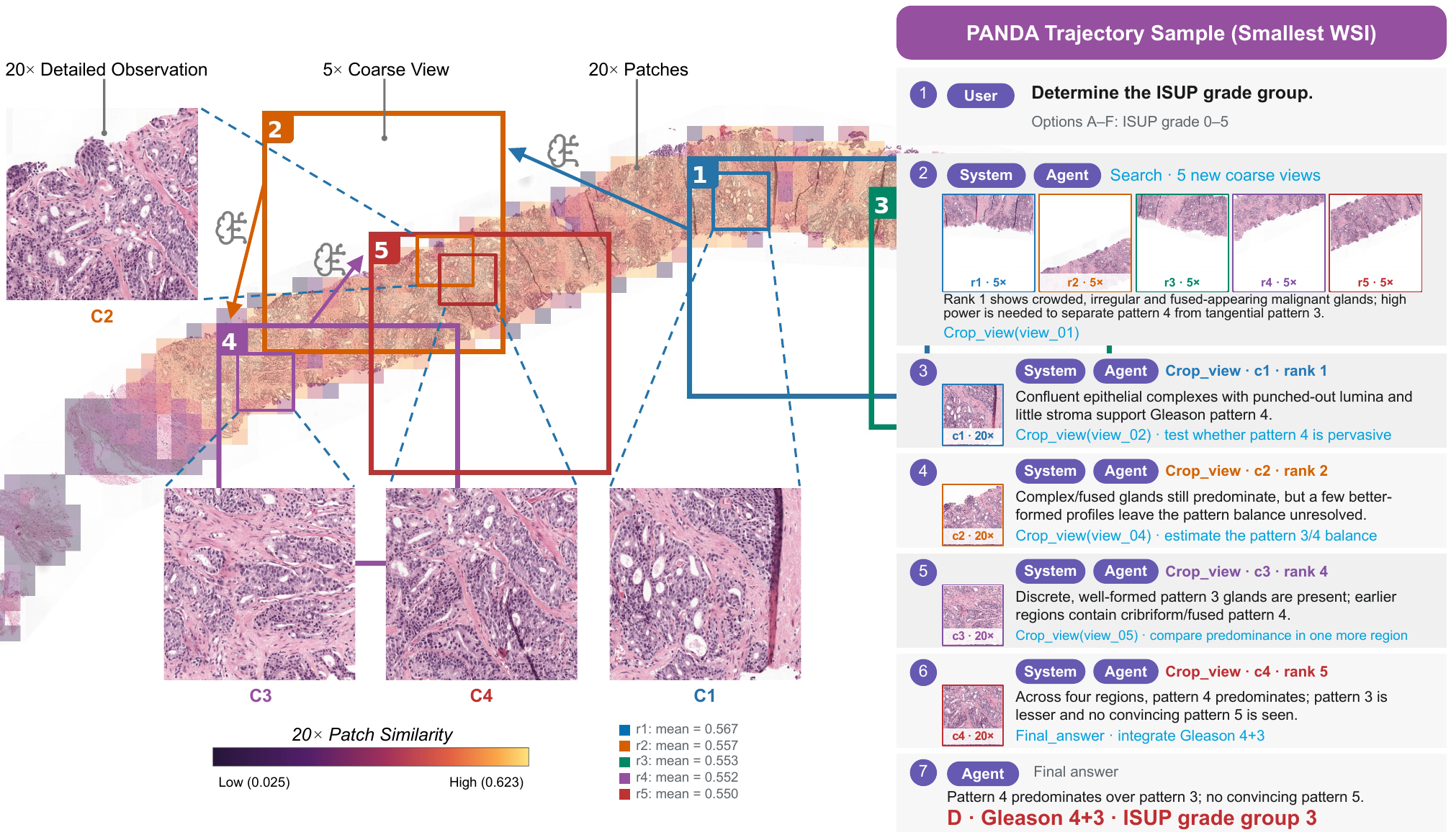}
\caption{\textbf{New observations guide subsequent inspection.} On a PANDA test WSI, the agent uses \Crop{} at $20\times$ to inspect regions returned by \Search{}. Left: inspected tissue locations. Right: recorded observations and decisions leading to the final International Society of Urological Pathology (ISUP) grade-group answer.}
\label{fig:trajectory-example}
\end{figure*}

\paragraph{Learning from successive observations.}
To test the value of conditioning subsequent inspections on new observations, we compare separately trained advance-planning and adaptive policies in the WSI environment.
We train two variants that plan all inspections before reading detailed observations, using either a thumbnail or $5\times$ views (Table~\ref{tab:advance-planning}).
A third starts from a thumbnail, skips \Search{}, and updates inspection decisions as new observations arrive.
The thumbnail supplies context across the slide, and the $5\times$ views show tissue architecture within retrieved regions.
With a thumbnail, adaptive inspection improves accuracy by 1.69 points, from 44.76\% to 46.45\%.
With $5\times$ views, WholeSight reaches 54.13\%, compared with 48.07\% for advance planning, a gain of 6.06 points. 
This supports the value of learning to use newly acquired visual evidence to guide subsequent inspection.

\begin{table*}[t]
\centering
\caption{\textbf{Local observation strategies at inference.} Accuracy (\%) with the trained WholeSight policy fixed.}
\label{tab:local-evidence}
\begingroup
\TenTableSetup
\begin{tabular*}{\textwidth}{@{\extracolsep{\fill}}>{\raggedright\arraybackslash}m{112pt}*{12}{r}@{}}
\TenSubsetDeltaHeader{Setting}
\TenSubsetDetailedEvidenceDataRows
\bottomrule
\end{tabular*}
\TenSubsetNote{$\Delta$ is the Overall change relative to adaptive inspection. The fixed-center control uses four local crops. Bold values mark each column's maximum; the bold row label identifies the reference strategy.}
\endgroup
\end{table*}

\begin{table*}[!tp]
\centering
\caption{\textbf{Interaction budget and visual context.} Accuracy (\%) with the trained WholeSight policy fixed.}
\label{tab:interaction-budget-context}
\begingroup
\TenTableSetup
\begin{tabular*}{\textwidth}{@{\extracolsep{\fill}}>{\raggedright\arraybackslash}m{65pt}*{12}{r}@{}}
\TenSubsetDeltaHeader{Setting}
\TenSubsetToolBudgetRows
\midrule
\TenSubsetCoarseViewRows
\midrule
\TenSubsetVisualHistoryRows
\bottomrule
\end{tabular*}
\TenSubsetNote{Bold values mark each column's maximum within a block; bold row labels identify the defaults. $\Delta$ is the change from WholeSight's default Overall accuracy of 54.13\%. Call limits include the initial \Search{}. Default retains the same interaction protocol and episode bounds as those used during training. History limits retain the latest $N$ returned images; full history matches training.}
\endgroup
\end{table*}

\paragraph{Selecting local observations at inference.}
For a complementary comparison, we keep the trained WholeSight policy fixed and vary how local evidence is supplied. Providing complete candidate regions at $20\times$ gives 47.56\% accuracy, and four crops at fixed centers give 50.07\%; adaptive inspection reaches 54.13\% (Table~\ref{tab:local-evidence}).
Adaptive inspection exceeds fixed centers in nine of ten evaluations; CAMELYON17 is the exception, at 65.80\% versus 66.80\%.
These results favor selecting local observations as reasoning proceeds.

\paragraph{A grading example.}
Figure~\ref{fig:trajectory-example} follows a PANDA test WSI from the five coarse views returned by \Search{} to the final grade-group decision.
The first crop shows confluent epithelial complexes with little intervening stroma, supporting Gleason pattern 4.
The agent then examines another region to assess how widely this pattern occurs.
The second crop still contains complex or fused glands, but better-formed profiles leave the balance between patterns 3 and 4 unresolved.
A later crop reveals discrete, well-formed pattern 3 glands.
The agent requests another regional comparison. Across the inspected regions, pattern 4 remains predominant, with pattern 3 as a smaller component and no convincing pattern 5. The final answer is Gleason $4+3$, corresponding to ISUP grade group 3.
More interaction cases are shown in Supplementary Section~\ref{app:qualitative}.

\subsection{Interaction budget and visual context}

\paragraph{Number of interactions.}
The policy can answer before reaching a call limit; once the limit is reached, its next turn is restricted to the terminal answer.
Three calls, allowing at most two local inspections after \Search{}, raise accuracy from 50.61\% to 52.98\% (Table~\ref{tab:interaction-budget-context}).
Six and eight calls reach 54.36\% and 54.26\%, close to the default 54.13\%.
Thus, much of the aggregate benefit is obtained with a small number of local inspections.

\paragraph{Coarse views.}
Increasing the candidate count from three to five raises overall accuracy from 51.96\% to 54.13\%.
Eight views give 53.42\%, so a larger candidate set does not further improve the aggregate result.
The additional views improve CAMELYON17 accuracy, while CPTAC and WSI-VQA perform better with five views.

\paragraph{Visual history.}
Retaining only the latest four, six, or ten images yields 53.08\%, 53.82\%, and 54.33\%, compared with 54.13\% for full history.
The window counts both the initial coarse views and subsequent crops. Once it is full, an older coarse view can leave the context as a new detailed observation arrives.
Across the tested history lengths, overall accuracy remains within 1.05 points of the full-history setting.
WSI-VQA reaches its highest accuracy with full history; CAMELYON16 and MultiPathQA-TCGA peak with the latest ten images.

\FloatBarrier

%% file: sections/discussion.tex
\section{Conclusion}
\label{sec:discussion}

WholeSight provides a framework that treats gigapixel WSIs as interactive environments for training a single agent to acquire tissue observations and reason.
Regional search and local inspection give the policy access to tissue architecture and cellular detail within a limited visual context.
The resulting 9B agent achieves 54.13\% overall accuracy, exceeding the strongest evaluated WSI system of comparable scale by 11.10 percentage points, with improvements over the original backbone across all tested tasks and slide sources.

The same learned policy acquires and interprets tissue evidence and generalizes across the evaluated pathology tasks and slide sources without source-specific fine-tuning.
Learning these decisions from WSI question-answer data without manual region annotations makes evidence acquisition part of the model's pathology reasoning capability.

%% file: sections/llm_usage.tex
\section*{LLM Usage Statement}
GPT-5.6-sol and GPT-6-astra assisted software implementation and review, dataset transformation, interpretation of experimental records, literature discovery, manuscript revision, and figure preparation. GPT-5.6-Sol-Medium generated the supervised tool-use trajectories, and GPT-5.6-Luna-Max reviewed recorded trajectories for semantic quality and checked answers to open questions against the reference answers, as described in Section~\ref{sec:learning}. The authors are responsible for the final manuscript, data handling, software, experimental interpretation, and disclosure of actual use.

%% file: sections/appendix.tex
\input{sections/appendix/core}
\input{sections/appendix/reviewer_experiments}
\input{sections/appendix/interaction_examples}
\makeatletter
\if@twocolumn
  \clearpage
  \global\@colroom\@colht
  \global\vsize\@colht
\else
  \FloatBarrier
\fi
\makeatother
\input{sections/appendix/prompt_interface}

%% file: sections/appendix/core.tex
\section{WSI Environment and Visual Access}
\label{app:interface}

\paragraph{Precomputed tissue patch features.}
Before interaction, we extract non-overlapping $256\times256$ tissue patches at $20\times$ on a regular grid. KEEP~\citep{keep} encodes each patch into a feature vector with 768 dimensions. We store each vector with the patch coordinates and dimensions in the original slide image, denoted level 0, along with the slide dimensions. The coordinates identify neighboring patches even where background regions leave gaps in the grid. KEEP remains fixed during policy training. Patch features are computed once and reused for \Search{} on that slide.

\paragraph{From pathology keywords to patch scores.}
\Search{} receives pathology keywords and the requested number of coarse views. Each returned coarse view depicts one selected candidate region. The KEEP text encoder embeds each keyword separately. Each embedding is normalized to unit length; their mean is then normalized again to obtain the retrieval query. Let $\mathbf t_j$ be the normalized embedding of keyword $j$ and $\mathbf f_i$ the normalized feature of tissue patch $i$. For $m$ keywords, the query and patch scores are
\begin{equation}
 \mathbf z = \frac{\sum_{j=1}^{m}\mathbf t_j}
 {\left\|\sum_{j=1}^{m}\mathbf t_j\right\|_2},
 \qquad s_i = \mathbf f_i^{\mathsf T}\mathbf z.
 \label{eq:appendix-search-score}
\end{equation}
The keyword and patch embeddings share the KEEP feature space. We compute their cosine similarities in batches and place each score at its patch position on the grid. The resulting map records keyword similarity across the slide.

\paragraph{Retrieval encoder choice.}
KEEP provides the text and image embedding space used by the main WholeSight experiments. We replace it with PLIP or CONCH at evaluation time while keeping the WholeSight policy and WSI harness protocol fixed. This changes the similarity scores used to rank candidate regions before returning coarse views. KEEP yields 54.13\% overall accuracy, compared with 51.29\% for PLIP and 50.00\% for CONCH (Table~\ref{tab:retrieval-encoder-ablation}).

KEEP gives the highest overall accuracy, leading PLIP by 2.84 points and CONCH by 4.13 points. Its advantage is largest on BRACS, at 39.85\% compared with 25.41\% and 27.24\%. It also gives higher accuracy on PANDA and WSI-VQA than either alternative. Some tasks favor another encoder, but KEEP provides the strongest aggregate performance for the trained policy. The training comparison in Table~\ref{tab:training-lineage} holds this encoder fixed throughout.

\begin{table*}[t]
\centering
\caption{\textbf{Retrieval encoder ablation.} Accuracy (\%) with the WholeSight policy and interaction protocol fixed.}
\label{tab:retrieval-encoder-ablation}
\begingroup
\TenTableSetup
\begin{tabular*}{\linewidth}{@{\extracolsep{\fill}}>{\raggedright\arraybackslash}m{65pt}*{12}{r}@{}}
\TenSubsetDeltaHeader{Encoder}
\TenSubsetEncoderRows
\bottomrule
\end{tabular*}
\TenSubsetNote{$\Delta$ is the change in Overall accuracy relative to KEEP, in percentage points. All encoders are evaluated on the same 2,956 questions. Bold values mark column maxima, including ties; the bold row label identifies the default KEEP setting.}
\endgroup
\end{table*}

\paragraph{From patch scores to candidate regions.}
The WSI harness evaluates every $16\times16$ window on the patch grid, moving by one patch between neighboring windows. Each window covers a candidate region of $4096\times4096$ pixels at $20\times$. The same tissue area occupies $1024\times1024$ pixels at $5\times$, or $8192\times8192$ level 0 pixels on a slide scanned at $40\times$. The conversion uses the stored patch coordinates and dimensions.

A candidate must contain tissue patches with stored features in at least 10\% of its 256 grid positions, or at least 26 patches. Its score is the mean similarity over those tissue patches,
\begin{equation}
 R(W)=\frac{1}{n_W}\sum_{i\in\mathcal I(W)}s_i,
 \qquad n_W=|\mathcal I(W)|\geq26,
 \label{eq:appendix-window-score}
\end{equation}
where $\mathcal I(W)$ contains the tissue patches with stored features in window $W$. Grid positions without a tissue feature do not enter the denominator. Summed area tables compute the similarity sum and patch count for the overlapping windows. Windows are ranked by $R(W)$. Ties favor windows with more tissue patches, then more patches whose scores are at or above the slide's 95th percentile. Remaining ties are resolved by ascending vertical and horizontal position.

Greedy nonmaximum suppression limits overlap among selected regions. A window is skipped when its intersection over union with an already selected window exceeds 0.25. Selection stops at the requested candidate count, which is five in the default setting. The returned set can be smaller when fewer windows satisfy these conditions.

\paragraph{Rendering the coarse views.}
For each selected window, the WSI harness reads the corresponding tissue from the slide pyramid and renders a $1024\times1024$ RGB image at $5\times$. The pyramid stores the slide at multiple sampling resolutions. OpenSlide selects the coarsest available level whose sampling is at least as fine as the requested output. The image is resampled to the output grid, with white padding for any area outside the slide. Each coarse view depicts one continuous candidate region. The policy receives these views together with their ranks and identifiers. The map of patch similarity scores is used only by the WSI harness.

Each view stores its level 0 bounding box and the coordinate transform between the rendered image and the slide. For a view covering $[X_0,Y_0,X_1,Y_1)$, a point $(u,v)$ in its $1024\times1024$ image maps to
\begin{equation}
 X=X_0+\frac{u}{1024}(X_1-X_0),
 \qquad Y=Y_0+\frac{v}{1024}(Y_1-Y_0).
 \label{eq:appendix-view-transform}
\end{equation}
The same transform maps the corners of a local crop request. Coordinates refer to pixel edges, with the upper bounds excluded.

\paragraph{Reading a detailed observation.}
\Crop{} takes a coarse view identifier and a bounding box in its $1024\times1024$ image at $5\times$.
The backend maps the selection to level 0 and reads the corresponding tissue at $20\times$,
subject to the tool's output-size and slide-boundary constraints.
The observation records the requested box, effective box, parent view, and any size or position adjustment.
Fixing local inspection at $20\times$ maintains a consistent physical scale across multi-source cohorts with varying native scan magnifications.

\paragraph{Episode state and visual history.}

Default training and evaluation retain the full image sequence, beginning with the \Search{} views and appending each successful crop. In the visual history ablation, the model context contains only the latest $N$ images from this sequence, with $N$ set to 4, 6, or 10. This limit applies to all returned images, so older coarse views and crops leave the visual context as new observations arrive. Table~\ref{tab:interaction-budget-context} keeps the model and interaction rules fixed while changing this image limit. Message formats and tool arguments are described in Appendix~\ref{app:prompts}.

\paragraph{Policy and harness boundary.}
WholeSight trains the agent's policy to generate \Search{} requests, select local inspections, interpret returned observations, and decide when to answer. Patch encoding, region ranking, rendering, and coordinate conversion are fixed operations of the WSI harness. Joint visual search and reasoning refers to reasoning and executable visual actions being produced by the same learned policy from the same evolving interaction history.

\input{sections/appendix/visual_preprocessing}

\section{Training Data and Trajectory Construction}
\label{app:data}

\paragraph{SFT trajectory collection and filtering.}

Training questions come from PathGen-Instruct~\citep{pathgen} and WSI-Bench~\citep{wsillava}, whose associated WSIs are derived from TCGA~\citep{tcga}. SFT uses complete interaction trajectories to initialize reasoning followed by valid tool calls and continued interpretation of the returned observations. The teacher MLLM (GPT-5.6-Sol-Medium) uses the same \Search{}/\Crop{} interface as WholeSight. It requests coarse views, may acquire detailed observations, and ends with a final answer. We sample 55,000 interaction trajectories covering 5,000 WSIs.

Reference answers are absent from the collection prompt and are introduced only after generation for checking and filtering.
We check each trajectory for executable tool calls, valid state transitions, and correct pairing between requests and returned observations. Closed questions are also checked against their reference labels. A judge (GPT-5.6-Luna-Max) that reads only text reviews the recorded trajectory for semantic quality and evaluates open answers against the references supplied by the source datasets. The judge reads the recorded trajectory and does not acquire new WSI observations. Because this text-only filter does not inspect tissue pixels, it screens for protocol consistency and textual support rather than pixel-level visual fidelity; multimodal verification or expert review would further tighten SFT filtering. After filtering, 24,200 complete trajectories are used for SFT.

\paragraph{Role of the SFT stage.}
The retained trajectories provide an interaction cold start for the student policy. Supervision follows the same reasoning, action, observation, and answer order used during rollout, including continued reasoning after tool returns. The teacher constructs the training trajectories and is not part of the test-time WSI agent. SFT provides a modest cold-start gain (+3.21 points overall; Table~\ref{tab:training-lineage}) with limited change in local lesion overlap, whereas subsequent online RL---optimizing directly from real WSI observations and task accuracy without the teacher or text judge---accounts for the remaining +8.80-point gain (73.3\% of the total improvement) and drives the observed gains in crop ROI overlap and \Search{}-hit accuracy (Tables~\ref{tab:roi-coverage} and~\ref{tab:roi-accuracy-ci}).

\paragraph{Multimodal sequence construction.}
Each selected trajectory becomes one multimodal training sequence. Actions, returned tissue observations, intermediate reasoning, and the terminal answer keep their original order. At every assistant turn, the sequence contains the visual evidence acquired up to that point.

Supervision covers assistant reasoning, tool requests, interpretation of observations, and the terminal answer; returned images and structured environment observations remain conditioning input. At each assistant turn, only the observations acquired up to that point are available.
The SFT loss covers reasoning, \Search{}/\Crop{} requests, interpretation of returned observations, and the terminal answer. System and user tokens, tool observations, and image content are used as conditioning input. Padding is excluded from the loss. Appendix~\ref{app:prompts} shows how these messages are rendered for the model.

Let $\mathcal D$ denote the retained trajectory dataset and $\mathcal A(\tau)$ the assistant spans in trajectory $\tau$. We optimize
\begin{equation}
 \mathcal L_{\mathrm{SFT}}(\theta)=
 -\mathbb E_{\tau\sim\mathcal D}
 \sum_{m\in\mathcal A(\tau)}\sum_{u\in m}
 \log\pi_\theta(x_u\mid x_{<u},I_{<u}),
 \label{eq:sft}
\end{equation}
where $I_{<u}$ contains the tissue observations acquired before token $u$. Actions and observations retain their original order.

\section{Online Rollout and Training Configuration}
\label{app:optimization}

Online training begins from the SFT initialization. The rollout set contains 5,000 closed QA pairs associated with 3,000 distinct WSIs. For each question, the policy samples eight rollouts. Model generation alternates with tool execution, and each returned observation is inserted before the next model turn.

A rollout interleaves model turns and environment observations. Let $y_t=(r_t,a_t)$ denote the reasoning and visual request or terminal answer generated at step $t$. The trajectory probability is
\begin{equation}
 \begin{aligned}
 p_\theta(y_{1:T}\mid q,S)
 &=\prod_{t=1}^{T}\pi_\theta\!\left(y_t\mid
 \mathcal C_{\rho}(q,y_{<t},o_{\leq t})\right),
 \\
 (s_{t+1},o_{t+1})&=\mathcal E(S,s_t,a_t).
 \end{aligned}
 \label{eq:trajectory-policy}
\end{equation}
The environment supplies $o_{t+1}$ after each executable visual action. It enters the context before the next policy decision.

\paragraph{Reward and relative advantage.}
Each trajectory receives the reward in Equation~\ref{eq:rl-reward}. $R_{\mathrm{acc}}$ is binary final answer correctness. $R_{\mathrm{fmt}}$ combines a bounded tool protocol score with penalties. The protocol score evaluates successful tool calls, argument validity, schema validity, and final answer validity. Process penalties apply to malformed, invalid, or duplicate actions. 

\input{sections/appendix/format_reward}

For the eight rollouts generated from one question, let $R_i$ denote the trajectory rewards. We compute
\begin{equation}
 A_i=\frac{R_i-\bar R}{s_R+\epsilon},
 \qquad
 \bar R=\frac{1}{8}\sum_{j=1}^{8}R_j,
 \label{eq:appendix-rl-advantage}
\end{equation}
where $s_R$ is the sample standard deviation within the group. A group with no reward variance contributes zero relative advantage. The same $A_i$ is assigned to the assistant spans generated by the model in trajectory $i$, including reasoning, tool requests, and the terminal answer. System and user messages, tool observations, and returned images remain conditioning context. We use asymmetric clipped policy optimization based on DAPO~\citep{dapo}. 

\paragraph{Role of policy optimization.}
Online RL is the optimization stage used after the SFT cold start. The answer and protocol rewards, group-relative advantage, and DAPO-based clipping are implementation choices for training the WSI interaction policy.

\begin{table}[htbp]
\centering\small
\caption{\textbf{Online training configuration.}}
\label{tab:config}
\begin{tabularx}{\linewidth}{m{0.57\linewidth}Y}
\toprule
Setting & Value\\
\midrule
Rollouts per question & 8\\
Training batch & 18 prompts\\
Actor learning rate & $10^{-6}$, constant\\
Weight decay & 0.01\\
Policy epochs per update & 1\\
Loss reduction & Mean over optimized assistant tokens\\
Lower / upper ratio clipping & 0.20 / 0.28\\
Dual clip parameter & 10\\
KL reward / actor KL loss & Disabled / disabled\\
Entropy coefficient & 0\\
Critic & Disabled\\
Maximum response length & 32,768 tokens\\
Maximum assistant turns & 12\\
Parallel tool calls & 1\\
Visual history & All returned images are retained\\
\bottomrule
\end{tabularx}
\end{table}

The training-stage comparison is reported in Table~\ref{tab:training-lineage} and Figure~\ref{fig:interaction-training}. The original model, SFT initialization, and RL checkpoints use the same questions and WSI harness. The trained WholeSight policy is held fixed for the local evidence, interaction budget, candidate count, and visual history comparisons in Tables~\ref{tab:local-evidence} and~\ref{tab:interaction-budget-context}.

\section{Evaluation Suite and Comparison Protocols}
\label{app:counts}

\paragraph{Evaluation suite.}
The evaluation suite contains 2,956 questions. Evaluation sources using slides from outside TCGA account for 2,066 questions, and sources using TCGA slides account for 890 questions. Table~\ref{tab:ten-subset-counts} lists the evaluation sources and their question counts, following the OOD/IND grouping and MultiPathQA markers in the main results.

\begin{table*}[t]
\centering\small
\caption{\textbf{Evaluation sources and question counts.}}
\label{tab:ten-subset-counts}
\label{tab:sources}
\begin{tabularx}{\linewidth}{m{0.27\linewidth}crY}
\toprule
Evaluation source & Domain & Questions & Task / question source\\
\midrule
BRACS & OOD & 547 & Diagnosis among seven categories~\citep{bracs}\\
CAMELYON16 & OOD & 399 & Metastasis presence~\citep{camelyon}\\
CAMELYON17 & OOD & 500 & Slide-level metastasis category~\citep{camelyon17}\\
CPTAC & OOD & 240 & SlideBench-CPTAC questions~\citep{slidechat}\\
GTEx$^\dagger$~\citep{gtex} & OOD & 183 & Organ recognition~\citep{giant}\\
PANDA$^\dagger$~\citep{panda} & OOD & 197 & ISUP/Gleason grading~\citep{giant}\\
MultiPathQA-TCGA$^\dagger$ & IND & 221 & TCGA component of MultiPathQA~\citep{giant}\\
Expert-VQA$^\dagger$ & IND & 128 & Questions written by experts~\citep{giant}\\
SlideBenchVQA$^\dagger$ & IND & 197 & SlideBench~\citep{slidechat} questions in MultiPathQA~\citep{giant}\\
WSI-VQA & IND & 344 & Choice questions~\citep{wsi_vqa}\\
\midrule
Total & & 2,956 & \\
\bottomrule
\end{tabularx}
\par\smallskip
\parbox{\linewidth}{\footnotesize $^\dagger$ Subsets of MultiPathQA. OOD and IND refer to slide source, following Section~\ref{sec:experiments}. \textbf{Evaluation is disjoint from training: every question and WSI slide from a patient represented in the training dataset is excluded.}}
\end{table*}

\paragraph{Scope of the source grouping.}
OOD and IND describe slide origin only: outside TCGA versus TCGA. Evaluation is disjoint from training, and the exclusion applies to the TCGA-based evaluation components as well. The analysis therefore measures generalization across the reported slide collections and pathology tasks; the labels are not a broader semantic OOD taxonomy.

\input{sections/appendix/distribution}

\subsection{Baseline Inputs and Scoring}
\label{app:external}

SlideChat~\citep{slidechat}, WSI-LLaVA~\citep{wsillava}, HistoSelect~\citep{histoselect}, PathAgent~\citep{pathagent}, and PathNavigate~\citep{pathnavigate} use their original WSI inputs and inference procedures. BEACON~\citep{beacon} also uses its original inference configuration. Table~\ref{tab:baseline-protocols} summarizes the visual input used for each comparison group.

\begin{table}[htbp]
\centering\small
\caption{\textbf{Visual input for the compared systems.}}
\label{tab:baseline-protocols}
\begin{tabularx}{\linewidth}{m{0.37\linewidth}Y}
\toprule
System & Visual input and inference\\
\midrule
SlideChat; WSI-LLaVA & Original WSI representation and slide-level inference\\
HistoSelect & Original tissue selection followed by SlideChat\\
PathAgent; PathNavigate & Original WSI agent procedure\\
BEACON & Original inference configuration\\
Lingshu-7B; MedGemma-1.5-4B-it; Patho-R1-7B & Five complete candidate regions read at $20\times$; one answer without further \Crop{}\\
Qwen2.5-VL-7B; Qwen3-VL-8B; original Qwen3.5-9B & The \Search{}/\Crop{} interface used by WholeSight\\
\bottomrule
\end{tabularx}
\end{table}

\paragraph{Coupling of visual access and reasoning.}
CPathAgent~\citep{cpathagent} uses staged supervised training within a unified pathology model, while AdaptivePath~\citep{adaptivepath} trains a Navigator separately from downstream interpretation and deliberation. PathAgent~\citep{pathagent} and PathNavigate~\citep{pathnavigate} organize iterative visual access through modular or inference-time procedures. WholeSight uses one MLLM policy for reasoning, executable visual actions, follow-up inspection, stopping, and the final answer. Retrieval and rendering remain fixed WSI harness operations.

For Lingshu, MedGemma, and Patho-R1, Qwen3.5 generates the pathology keywords used to retrieve five candidate regions. Each region is read from the WSI at $20\times$ over the same tissue area shown in its $5\times$ coarse view. The model receives all five images before answering. In adaptive inspection, the policy reviews the coarse views before choosing local regions. Because these medical MLLMs operate in a single pass without native multi-turn WSI tool interfaces, providing full candidate regions at $20\times$ preserves high-magnification coverage across the retrieved areas rather than discarding peripheral tissue via arbitrary sub-crops.

For each evaluation source, accuracy uses all questions as its denominator. For Lingshu, MedGemma, and Patho-R1, answer recovery maps the generated text to the available choices using only that text and the choice descriptions. The recovered choice is then compared with the gold label. Unrecoverable predictions count as incorrect. The other systems use the benchmark answer parser. Overall accuracy is the number of correct answers divided by the full set of 2,956 questions.

\paragraph{Confidence intervals.}
We use a question-level stratified bootstrap, resampling within each evaluation subset at its original sample size and micro-averaging over the resulting questions.
The bootstrap distribution is computed exactly by convolving $\mathrm{Binomial}(n_s,k_s/n_s)$ correct-count distributions across subsets, where $k_s$ of $n_s$ answers are correct; the 2.5th and 97.5th percentiles give the 95\% interval.
These intervals reflect question-sampling uncertainty, excluding within-patient or within-WSI dependence and training-seed variation.
Table~\ref{tab:overall-accuracy-ci} covers all full-test settings ($n=2,956$); Table~\ref{tab:source-accuracy-ci} applies the same calculation within OOD and IND.

\input{results/overall_accuracy_ci_table}
\input{results/source_accuracy_ci_table}

\paragraph{Inspection planning.}
The three alternative policies in Table~\ref{tab:advance-planning} are trained separately with the same training configuration and hyperparameters as WholeSight (Table~\ref{tab:config}).
Only the prompts and context inputs change to implement the inspection protocols below, which are used consistently for trajectory collection, training rollouts, and evaluation.
Training and evaluation share the default interaction bounds and visual history in Table~\ref{tab:config} and the $20\times$ crop rendering settings in Appendix~\ref{app:interface}.
The thumbnail variants omit \Search{} and start from a whole-slide thumbnail generated with OpenSlide's \texttt{get\_thumbnail((2560, 2560))} during both training and testing, preserving the slide's aspect ratio with neither dimension exceeding 2560 pixels.
The two advance-planning variants generate their complete crop plans from the thumbnail or the $5\times$ views returned by \Search{}, respectively.
All crop locations are fixed before any detailed observations are returned; the model then uses the collected crops to reason and answer.
The adaptive thumbnail variant instead decides whether and where to inspect next after each returned observation, as WholeSight does with its $5\times$ views.
The initial \Search{} or thumbnail acquisition counts as one tool call.
For advance planning, each $20\times$ image returned from the plan counts as one additional tool call.

\paragraph{Controlled interaction settings.}
The fixed-policy interaction controls keep the trained WholeSight weights unchanged. The local evidence comparison changes how tissue at high magnification is presented after \Search{}. The full region control reads the entire tissue area of each candidate at $20\times$. The fixed-center control receives five candidate views from \Search{} and takes one center crop from each of the views ranked 1--4, yielding four crops in total. Each crop requests $[256,256,768,768]$ in its parent $5\times$ coarse-view coordinate system. The tool's output-size limit reduces the effective region to the central $256\times256$ pixels ($[384,384,640,640]$ in that view), returned as a $1024\times1024$ image at $20\times$. The harness supplies all four crops before the model answers, without model decisions between crops. Adaptive inspection chooses its local boxes from the evolving context.

The call budget comparison limits the total number of tool calls, including the initial \Search{}. A limit of one requires an answer from the coarse views. Default evaluation matches the training protocol and episode bounds in Table~\ref{tab:config} (up to 12 assistant turns with single-tool turns); it imposes no additional evaluation cap. The policy can answer before reaching a limit. Once the imposed call limit is reached, the next turn is restricted to a terminal answer. The remaining comparisons change the candidate count or retain only the latest $N$ images in context. Full history keeps all returned images, as in training.

Search-only inference removes local inspection. The full-region and fixed-center settings supply
high-magnification tissue without policy-selected locations; adaptive inspection lets the policy choose
local observations from its current context.

\input{results/visual_budget_table}

Table~\ref{tab:visual-token-budget} reports visual input and tool use per question.
WholeSight uses an average of 3.49 tool calls, compared with 4.02 for the original backbone and 5.00 for fixed centers.
Its 7,465.24 new visual tokens per question are 8.42\% fewer than the original backbone and 18.88\% fewer than fixed centers.
The table also reports the three separately trained policies from Table~\ref{tab:advance-planning}.
With five coarse views, advance planning averages 3.92 tool calls and 7,864.39 new visual tokens per question.
Starting from a thumbnail, advance planning and adaptive inspection average 4.33 and 4.64 calls and 7,915.62 and 8,575.38 new visual tokens, respectively.

\paragraph{Training comparison.}
RL-272 is the terminal checkpoint of the completed run; RL-104 and RL-192 are intermediate snapshots.
The checkpoints were not selected by test performance.
The 8.80-point gain from SFT to RL measures the effect of the training stage on the complete policy.
It does not separate the contributions of \Search{}, \Crop{}, trainable modules, reward components, or additional training compute.
The checkpoints trace a single training run.

\paragraph{Evaluation scope.}
The Qwen baselines share WholeSight's visual interface and test the effect of policy training;
systems with their own WSI procedures provide comparisons between complete systems.
The ROI analysis in Appendix~\ref{app:roi-coverage} measures overlap with dataset annotations.
Neither answer accuracy nor annotation overlap establishes complete lesion recall or performance against an oracle retrieval policy.
The tool-call study measures how accuracy changes with the available number of actions, without identifying a latency or accuracy--cost optimum.
The reported experiments do not establish prospective clinical utility or expert-level localization.

%% file: sections/appendix/visual_preprocessing.tex
\subsection{Offline WSI preprocessing}
\label{app:preprocessing}

WSI preprocessing uses TRIDENT with OpenSlide for image reading and HEST for tissue segmentation at $10\times$
with confidence threshold 0.5. Artifact removal is enabled, holes are retained as tissue,
and explicit pen-mark removal is disabled. Coordinates are generated at $20\times$ with
$256\times256$ patches and zero overlap within the segmented tissue region.
Within this segmented region, the minimum required tissue proportion per patch is 0.0.
KEEP~\citep{keep} remains frozen. Its input transform uses bicubic resize to 224 pixels,
a $224\times224$ center crop, conversion to a tensor, and channel normalization
with mean $(0.485,0.456,0.406)$ and standard deviation $(0.229,0.224,0.225)$.
Feature extraction uses FP16 with batch size 64. HDF5 files store patch coordinates and 768-dimensional FP16 feature vectors (1.5\,KB per patch excluding coordinate metadata).
Features are computed once per slide and reused across training rollouts or evaluation queries.
The tissue threshold used for the MMD analysis in Appendix~\ref{app:distribution} is an analysis-specific filter.

These offline encoder inputs are distinct from the rendered images supplied to the MLLM during interaction.

%% file: sections/appendix/format_reward.tex
\paragraph{Format reward.}
The format term in Equation~\ref{eq:rl-reward} is
\begin{equation}
R_{\mathrm{fmt}}=0.20P+\sum_t p_t,
\label{eq:exact-format-reward}
\end{equation}
where
\begin{equation}
\begin{split}
P={}&0.30\,\mathbb{I}_{\mathrm{search}}
 +0.30\,\mathbb{I}_{\mathrm{tool\ format}}\\
 &+0.25\,\mathbb{I}_{\mathrm{schema/state}}
 +0.15\,\mathbb{I}_{\mathrm{terminal}}.
\end{split}
\end{equation}
The indicators require a valid \Search{} call, valid format for every tool action,
valid schema and state for every tool action, and a valid terminal format, respectively.
Both tool-wide indicators additionally require at least one tool action.
The positive protocol contribution is at most 0.20; the process terms $p_t$ are nonpositive.

\begin{table*}[t]
\centering\small
\caption{\textbf{Penalties for invalid actions and truncated sequences.} A trajectory may incur multiple penalties, which are added together.}
\label{tab:format-penalties}
\begin{tabularx}{\linewidth}{rY}
\toprule
Penalty & Trigger\\
\midrule
$-0.50$ & Truncated generation; malformed tool XML; invalid parameter JSON; duplicate parameter; unexpected parameter text; empty tool arguments; first action is not a tool call; first tool is not \Search{}; unknown tool.\\
$-0.35$ & Invalid tool schema, view identifier, or bounding box.\\
$-0.25$ & Default penalty for other failed tools; invalid non-tool actions, applicable nonterminal format errors, or absence of a valid terminal answer.\\
Additional $-0.10$ & Repeated step.\\
Additional $-0.50$ & Truncated training sequence; this penalty is added to any penalties incurred before truncation.\\
\bottomrule
\end{tabularx}
\end{table*}

Strict terminal-format validation requires the complete
\texttt{<think>...</think><answer>...</answer>} envelope,
with each opening and closing tag appearing once, nonempty contents, no XML-like tags inside the reasoning,
and a legal option label in the answer.
Answer correctness is scored separately by recovering the legal answer after the closing reasoning tag
and comparing it with the reference label.

%% file: sections/appendix/distribution.tex
\subsection{Distribution of WSI representations}
\label{app:distribution}
Following the representation-distribution analysis in Extended Data Table 3b of Yang et al.~\cite{yang2024limits}, we compare six external WSI cohorts with TCGA Train and include a self-comparison within TCGA as a reference. After image quality control and patient deduplication, we sampled 100 observations per cohort without replacement (seed 42), retaining one WSI per patient where identifiers were available. For CAMELYON16 and PANDA, patient identifiers were unavailable and deduplicated WSIs served as the sampling units.

Cohort selection used 512-pixel patches with an 80\% tissue threshold.
Each WSI was represented by the mean of up to 64 frozen KEEP tissue-patch embeddings sampled uniformly without replacement from the TRIDENT tissue coordinates, with patch-level and subsequent WSI-level L2 normalization.
Patch sampling used seed 20261110; cohort sampling and label permutation used seed 42. Feature patches were read as $256\times256$ pixels at a target $0.5\,\mu$m/pixel and required at least 50\% tissue.

We used biased empirical Gaussian-kernel MMD, including diagonal terms, with one bandwidth equal to the pooled median non-diagonal Euclidean distance. Significance was assessed using 49,999 observation-level label permutations and add-one upper-tail $p$ values. Reported $p$ values are Bonferroni-adjusted.

For normalized slide features $x_i$ and $y_j$, the reported distance is the square root of the biased estimate
\begin{equation}
\begin{split}
\widehat{\mathrm{MMD}}^{\,2}={}&\frac{1}{n^2}\sum_{i,i'}k(x_i,x_{i'})
+\frac{1}{m^2}\sum_{j,j'}k(y_j,y_{j'})\\
&-\frac{2}{nm}\sum_{i,j}k(x_i,y_j),
\end{split}
\end{equation}
where $k(x,y)=\exp(-\|x-y\|_2^2/(2\sigma^2))$ and the pooled bandwidth is $\sigma=1.080287$.
The cohort sampling units are patients where available and deduplicated slides otherwise;
they are distinct from the question counts used for answer accuracy.

\begin{table}[htbp]
\centering\small
\caption{\textbf{WSI representation distributions relative to TCGA Train.} Each cohort contains 100 observations.}
\label{tab:wsi_distribution_yang}
\begin{tabular}{lrr}
\toprule
Comparison cohort & MMD & Adjusted $p$\\
\midrule
TCGA self-comparison & 0.099 & n.s. \\
\midrule
BRACS & 0.446 & ***\\
CAMELYON16 & 0.532 & ***\\
CAMELYON17 & 0.472 & ***\\
CPTAC & 0.232 & ***\\
GTEx & 0.385 & ***\\
PANDA & 0.583 & ***\\
\bottomrule
\end{tabular}
\par\smallskip
\parbox{\linewidth}{\footnotesize Gaussian-kernel MMD in frozen KEEP features. Reported $p$ values are Bonferroni-adjusted, with 49,999 label permutations per test.}
\end{table}

In the frozen KEEP representation space, all six external WSI cohorts of OOD evaluation subsets differed from TCGA Train (MMD 0.232--0.583; Bonferroni-adjusted $p < 0.001$ for each; Table~\ref{tab:wsi_distribution_yang}).

%% file: results/overall_accuracy_ci_table.tex
\begin{table*}[!tp]
\centering
\caption{\textbf{Accuracy with 95\% confidence intervals.} Each setting is evaluated on the full set of 2,956 questions. Values are percentages.}
\label{tab:overall-accuracy-ci}
\begingroup
\fontsize{9}{10.5}\selectfont
\setlength{\tabcolsep}{5pt}
\renewcommand{\arraystretch}{1.0}
\begin{tabular*}{\textwidth}{@{\extracolsep{\fill}}lrr@{}}
\toprule
Model / setting & Overall accuracy & 95\% CI\\
\midrule
\multicolumn{3}{@{}l}{\emph{Compared models (Table~\ref{tab:ten-subset})}}\\
SlideChat & 27.88 & [26.42, 29.33]\\
WSI-LLaVA & 39.88 & [38.19, 41.58]\\
HistoSelect & 43.03 & [41.44, 44.62]\\
PathAgent & 29.26 & [27.77, 30.75]\\
PathNavigate & 36.91 & [35.32, 38.53]\\
BEACON & 30.04 & [28.52, 31.60]\\
Lingshu-7B & 35.05 & [33.46, 36.64]\\
MedGemma-1.5-4B & 37.42 & [35.83, 39.01]\\
Patho-R1-7B & 39.41 & [37.79, 41.04]\\
Qwen2.5-VL-7B & 32.51 & [30.99, 34.07]\\
Qwen3-VL-8B & 34.91 & [33.29, 36.54]\\
Original Qwen3.5-9B + WSI harness & 42.12 & [40.46, 43.78]\\
WholeSight (default, RL-272) & 54.13 & [52.40, 55.85]\\
\midrule
\multicolumn{3}{@{}l}{\emph{Training and evidence controls (Tables~\ref{tab:training-lineage}, \ref{tab:training-attribution}, and~\ref{tab:training-controls-detail})}}\\
SFT (step 378) & 45.33 & [43.64, 47.02]\\
RL-104 & 46.08 & [44.38, 47.77]\\
RL-192 & 51.32 & [49.63, 53.01]\\
Fixed Qwen3.5 history; WholeSight answer & 47.90 & [46.21, 49.63]\\
Original Qwen3.5-9B; \Search{} only & 41.37 & [39.68, 43.06]\\
WholeSight; \Search{} only (one call) & 50.61 & [48.92, 52.30]\\
\midrule
\multicolumn{3}{@{}l}{\emph{Inspection strategies (Tables~\ref{tab:advance-planning} and~\ref{tab:local-evidence})}}\\
Thumbnail; advance planning & 44.76 & [43.06, 46.45]\\
$5\times$ views; advance planning & 48.07 & [46.38, 49.76]\\
Thumbnail; adaptive inspection & 46.45 & [44.72, 48.17]\\
Full candidate regions at $20\times$ & 47.56 & [45.91, 49.22]\\
Crops at fixed centers & 50.07 & [48.38, 51.76]\\
\midrule
\multicolumn{3}{@{}l}{\emph{Interaction budget and visual context (Table~\ref{tab:interaction-budget-context})}}\\
At most 3 tool calls & 52.98 & [51.29, 54.67]\\
At most 6 tool calls & 54.36 & [52.64, 56.09]\\
At most 8 tool calls & 54.26 & [52.57, 55.95]\\
3 coarse views & 51.96 & [50.27, 53.65]\\
8 coarse views & 53.42 & [51.69, 55.14]\\
Latest 4 images & 53.08 & [51.39, 54.77]\\
Latest 6 images & 53.82 & [52.10, 55.55]\\
Latest 10 images & 54.33 & [52.64, 56.02]\\
\midrule
\multicolumn{3}{@{}l}{\emph{Retrieval encoder and query controls (Tables~\ref{tab:retrieval-encoder-ablation} and~\ref{tab:search-query-controls})}}\\
PLIP & 51.29 & [49.59, 52.98]\\
CONCH & 50.00 & [48.31, 51.69]\\
KEEP input: full question & 50.88 & [49.15, 52.60]\\
KEEP input: fixed pathology text & 50.85 & [49.12, 52.57]\\
\bottomrule
\end{tabular*}
\par\smallskip
\parbox{\textwidth}{\footnotesize The default WholeSight row also applies to five coarse views, full visual history, adaptive inspection, KEEP, and model-generated search keywords. Tool-call limits include the initial \Search{}.}
\endgroup
\end{table*}

%% file: results/source_accuracy_ci_table.tex
\begin{table*}[!tp]
\centering\small
\caption{\textbf{Accuracy by slide source with 95\% confidence intervals.} Values are percentages, micro-averaged within each source group.}
\label{tab:source-accuracy-ci}
\begin{tabular*}{\textwidth}{@{\extracolsep{\fill}}lrrrr@{}}
\toprule
\multirow{2}{*}{Model} & \multicolumn{2}{c}{OOD ($n=2,066$)} & \multicolumn{2}{c}{IND ($n=890$)}\\
\cmidrule(lr){2-3}\cmidrule(lr){4-5}
& Accuracy & 95\% CI & Accuracy & 95\% CI\\
\midrule
Original Qwen3.5-9B & 44.19 & [42.21, 46.18] & 37.30 & [34.16, 40.45]\\
WholeSight & 56.05 & [54.02, 58.08] & 49.66 & [46.40, 52.92]\\
\bottomrule
\end{tabular*}
\end{table*}

%% file: results/visual_budget_table.tex
\begin{table}[!htbp]
\centering
\caption{\textbf{Visual input and tool use per question.} The initial \Search{} or thumbnail acquisition counts as one tool call; each subsequent $20\times$ image counts as another, including in advance planning.}
\label{tab:visual-token-budget}
\begingroup
\fontsize{8}{9.4}\selectfont
\setlength{\tabcolsep}{2pt}
\begin{tabular*}{\columnwidth}{@{\extracolsep{\fill}}>{\raggedright\arraybackslash}m{83pt}rrrr@{}}
\toprule
\multirow{2}{*}{Setting} & \multirow{2}{*}{\shortstack{Coarse\\views}} & \multicolumn{2}{c}{Tool calls} & \multirow{2}{*}{\shortstack{New visual\\tokens}}\\
\cmidrule(lr){3-4}
& & Mean & Median & \\
\midrule
Qwen3.5-9B; \Search{} + \Crop{} & 5 & 4.02 & 4 & 8,151.50\\
WholeSight; adaptive inspection & 5 & 3.49 & 3 & 7,465.24\\
WholeSight; fixed centers & 5 & 5.00 & 5 & 9,202.49\\
WholeSight; \Search{} only & 5 & 1.00 & 1 & 5,104.41\\
\midrule
\multicolumn{5}{@{}l}{\emph{Separately trained policies (Baselines in Table~\ref{tab:advance-planning})}}\\
$5\times$ views; advance planning & 5 & 3.92 & 4 & 7,864.39\\
Thumbnail; advance planning & --- & 4.33 & 4 & 7,915.62\\
Thumbnail; adaptive inspection & --- & 4.64 & 4 & 8,575.38\\
\bottomrule
\end{tabular*}
\par\vspace{2pt}
\parbox{\columnwidth}{\fontsize{8}{9.5}\selectfont\raggedright
Coarse views denotes the candidate count requested through \Search{}; --- denotes thumbnail initialization without \Search{}. Visual tokens count each newly supplied image once, including the initial images and detailed observations; repeated use of an image in later turns is not counted again.}
\endgroup
\end{table}

%% file: sections/appendix/reviewer_experiments.tex
\section{Evidence Acquisition and Additional Controls}
\label{app:additional-controls}

\input{results/training_controls_details}

\subsection{Search-query formulation}
The default \Search{} call uses the policy's keyword list, whose items are encoded separately by KEEP and fused as described in Appendix~\ref{app:interface}.
The controls in Table~\ref{tab:search-query-controls} change only the text supplied to the \Search{} tool, keeping the trained policy and all other evaluation settings fixed.
The full-question control uses the original question text verbatim, preserving punctuation and spacing, with no appended answer choices.
The fixed-text control uses "histopathology, tissue architecture, cellular morphology, nuclear atypia, tumor, stroma, necrosis, inflammation" for every question and every call.
Both controls encode one complete string, without splitting sentences or comma-separated terms.

Generated keywords yield 54.13\% overall accuracy, compared with 50.85\% for the fixed pathology text and 50.88\% for the full question, corresponding to gains of 3.28 and 3.25 percentage points, respectively.
\input{results/search_query_table}

\subsection{Overlap with annotated diagnostic regions}
\label{app:roi-coverage}

In this study, diagnostic-region annotations are available only for four evaluation subsets and are used here to assess the policy's inspections.

\paragraph{Metric and eligible cases.}
For each eligible case, a hit means that at least one inspected view has positive-area
intersection with a target reference region.
The \Search{} hit rate uses all coarse views returned by \Search{} and consumed by the policy;
the crop rate uses only consumed crops.
These are case-level any-hit rates, not the fraction of annotated area covered and not IoU-thresholded detection rates.
An eligible case with no crop remains in the crop denominator and counts as a miss.
Cases with unavailable reference geometry are excluded from the eligible set.
The analysis uses candidate-region boxes returned by \Search{} and effective crop boxes in slide coordinates, removes padding outside the slide,
and measures the enclosed annotation areas.
The same eligible sets and geometric rules are used for all three models.

\input{results/roi_hit_table}

Table~\ref{tab:roi-coverage} reports the hit rates and answer accuracy conditioned on overlap between the \Search{} views and the annotated regions.
WholeSight has higher \Search{} and crop hit rates than both SFT and the original model on all four subsets.
Relative to SFT, crop hit rates increase by 14.39 points on CAMELYON16, 29.41 on CAMELYON17 micro/macro, 12.44 on BRACS, and 54.01 on PANDA;
\Search{} hit rates increase by 3.11--10.07 points. Differences are computed from the underlying counts before rounding.
Because the metric counts any hit per case, it can reflect both whether the policy crops and where it crops;
it does not isolate coordinate quality at a matched number of inspections.
On CAMELYON16, WholeSight answers 93.83\% of \Search{}-hit cases and 48.28\% of \Search{}-miss cases correctly.
Table~\ref{tab:roi-accuracy-ci} summarizes answer accuracy and confidence intervals for all three models across the 696 eligible cases, with separate aggregates for \Search{} Hit and Miss.

\input{results/roi_accuracy_ci_table}

\paragraph{CAMELYON16.}
The references are expert-reviewed tumor regions, with exclusion regions removed~\citep{camelyon}.
Of 160 positive slides with XML annotations, the primary set retains 139 with complete annotations and
excludes 21 slides documented as non-exhaustively annotated.

\paragraph{CAMELYON17.}
The release provides annotations for 50 positive slides. The primary analysis uses the 34 slides
with micro- or macrometastases, 17 of each, and excludes the 16 cases with isolated tumor cells (ITCs)~\citep{camelyon17}.
The micro/macro annotations are intended to be exhaustive; ITC annotations are non-exhaustive.

\begin{figure*}[!tp]
\centering
\includegraphics[width=\linewidth]{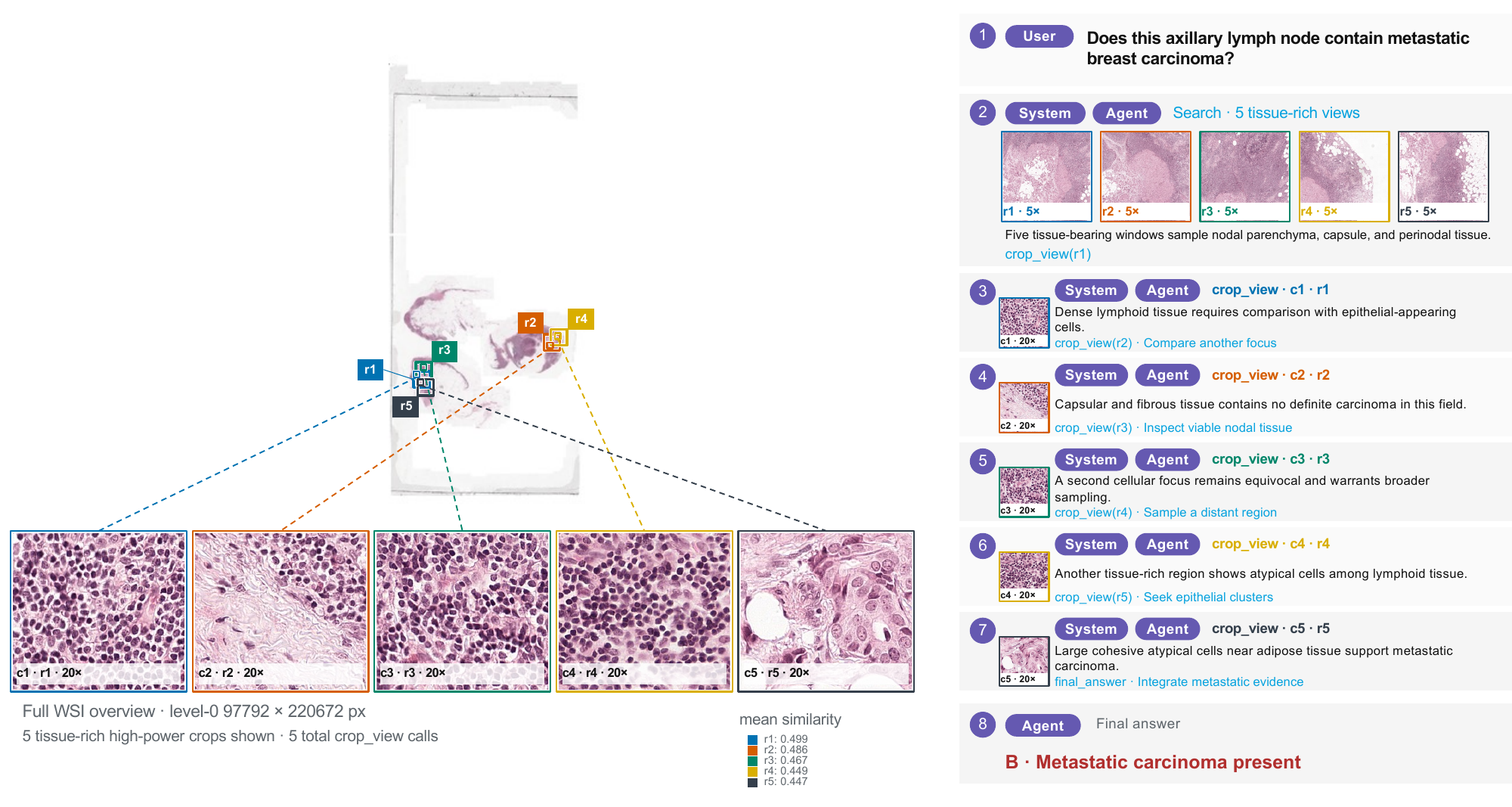}
\caption{\textbf{Sampling nodal and perinodal tissue (CAMELYON16).}
}
\label{fig:trajectory-v7-cam16}
\end{figure*}

\paragraph{BRACS.}
The references are selected diagnostic ROIs labeled by histological category~\citep{bracs}.
They are not an exhaustive mask of every diagnostically relevant region in the WSI,
and the target categories include normal and benign tissue as well as malignancy.
The primary set contains 386 slides with a reference ROI matching the question's target category;
one additional annotated slide has no ROI of that category and is excluded.

\paragraph{PANDA.}
The references are semi-automated masks whose labels and granularity differ by contributing center~\citep{panda}.
The cancer classes are labels 3--5 for Radboud and label 2 for Karolinska;
the masks have varying precision and do not constitute uniform manual pixel-level ground truth.
Masks were available for 192 of the 197 evaluation slides. The primary set uses the 137 slides
with positive ISUP grade and a nonempty cancer mask; 54 negative slides and one positive slide with an empty cancer reference
are excluded, as are the five slides without masks.
Geometry uses the finest stored mask level containing at most 32 million pixels,
with fractional boundary-area integration and no label interpolation.

\paragraph{Annotation scope.}
The selected BRACS ROIs and PANDA masks need not include every diagnostically informative region.
A low hit rate on these references does not by itself show that the model found no useful evidence.
Diagnostic cues outside the supplied reference regions may also contribute to correct answers.
We report changes within each dataset under the same annotation protocol, since the absolute rates
use references with different purposes and completeness.

\makeatletter
\if@twocolumn\newpage\fi
\makeatother
\subsection{Answering versus evidence acquisition}
\label{app:evidence-attribution}

\paragraph{Separating answering from visual access.}
A central question is whether interaction training merely improves answer generation or also teaches the policy to acquire more informative visual evidence.
Rather than inferring acquisition quality from overall accuracy alone, complementary controls separate these effects.
First, Table~\ref{tab:training-attribution}a fixes the original \VLM{} interaction history (acquired observations and preceding reasoning) and replaces only the terminal answerer, raising accuracy from 42.12\% to 47.90\%; allowing WholeSight to generate its own trajectory adds a further +6.23 points to 54.13\%.
Second, Table~\ref{tab:training-attribution}b isolates local inspection: adding \Crop{} yields +3.52 points for WholeSight (50.61\% to 54.13\%), versus +0.75 points for the original backbone (41.37\% to 42.12\%).
In a separate comparison using the full \Search{} and \Crop{} policy, replacing model-generated keywords with the full question or fixed pathology text lowers accuracy by 3.25 and 3.28 points, respectively (Table~\ref{tab:search-query-controls}).

\paragraph{Convergent evidence for observation-conditioned inspection.}
Additional controls verify that the policy adapts where to look based on newly acquired observations.
Under identical training settings and $5\times$ initial views, separately trained adaptive inspection outperforms advance planning by +6.06 points (54.13\% versus 48.07\%; Table~\ref{tab:advance-planning}).
Holding WholeSight fixed at inference, policy-selected crops exceed fixed-center crops by +4.06 points (Table~\ref{tab:local-evidence}) while using fewer tool calls (3.49 versus 5.00; 3.92 for $5\times$ advance planning) and fewer new visual tokens (7,465.24 versus 9,202.49 and 7,864.39; Table~\ref{tab:visual-token-budget}).
Independently of accuracy, spatial evaluation against diagnostic annotations (Table~\ref{tab:roi-coverage}) confirms that online RL raises both \Search{} and crop hit rates over both the original backbone and SFT on all four annotated subsets, with \Search{}-hit accuracy rising from 31.53\% after SFT to 51.47\% (Table~\ref{tab:roi-accuracy-ci}).
Although no single comparison isolates every factor in full causal separation, these six lines of evidence---fixed-history answering, \Crop{} marginal gain, learned \Search{} queries, advance-planning controls, budget-favorable local selection, and spatial ROI overlap---converge on a clear conclusion: the gains cannot be reduced to improved terminal answering, and reflect learned, observation-conditioned evidence acquisition coupled with reasoning.
\makeatletter
\if@twocolumn\newpage\fi
\makeatother

%% file: results/training_controls_details.tex
\subsection{Per-dataset results for training controls}
\label{app:training-controls}
Table~\ref{tab:training-controls-detail} reports the per-dataset results underlying the compact comparisons in Table~\ref{tab:training-attribution}.
The Search-only control removes local inspection from the original Qwen3.5-9B model.
The answer-continuation control transfers that model's reasoning prefix and acquired observations to WholeSight for the terminal answer, without further evidence acquisition.
Full-interface reference results are in Table~\ref{tab:ten-subset}; WholeSight's Search-only results are in Table~\ref{tab:interaction-budget-context}.

\begin{table*}[t]
\centering
\caption{\textbf{Per-dataset results for training controls.} Accuracy (\%) for original-model Search-only inference and WholeSight answering from the original model's interaction history.}
\label{tab:training-controls-detail}
\begingroup
\TenTableSetup
\begin{tabular*}{\textwidth}{@{\extracolsep{\fill}}>{\raggedright\arraybackslash}m{105pt}*{11}{r}@{}}
\TenSubsetHeader{Control}
\TenSubsetTrainingControlRows
\bottomrule
\end{tabular*}
\TenSubsetNote{All models use existing checkpoints without retraining.}
\endgroup
\end{table*}

%% file: results/search_query_table.tex
\begin{table*}[t]
\centering
\caption{\textbf{Text input to KEEP.} Accuracy (\%) with the trained WholeSight policy and all other evaluation settings fixed.}
\label{tab:search-query-controls}
\begingroup
\TenTableSetup
\fontsize{8}{9.4}\selectfont
\begin{tabular*}{\textwidth}{@{\extracolsep{\fill}}>{\raggedright\arraybackslash}m{104pt}*{11}{r}@{}}
\toprule
\multirow{2}{*}{\TenHead{KEEP input}} & \multicolumn{6}{c}{\TenHead{OOD}} & \multicolumn{4}{c}{\TenHead{IND}} & \multirow{2}{*}{\TenHead{Overall}}\\
\cmidrule(lr){2-7}\cmidrule(lr){8-11}
& \TenHead{BRACS} & \TenHead{C16} & \TenHead{C17} & \TenHead{CPTAC} & \TenHead{GTEx$^\dagger$} & \TenHead{PANDA$^\dagger$} & \TenHead{TCGA$^\dagger$} & \TenHead{Expert$^\dagger$} & \TenHead{Slide$^\dagger$} & \TenHead{WQ} & \\
\midrule
Full question & 37.11 & 74.69 & 63.40 & 51.67 & 54.64 & 22.34 & 32.58 & 53.91 & 53.30 & 50.00 & 50.88\\
Fixed pathology text & 39.49 & 76.94 & 64.40 & 52.08 & 48.09 & 23.86 & 25.34 & 53.91 & 55.84 & 47.38 & 50.85\\
\textbf{Generated keywords (default)} & \textbf{39.85} & \textbf{79.70} & \textbf{65.80} & \textbf{53.33} & \textbf{57.38} & \textbf{30.46} & \textbf{35.29} & \textbf{56.25} & \textbf{56.85} & \textbf{52.33} & \textbf{54.13}\\
\bottomrule
\end{tabular*}
\TenSubsetNote{Bold values mark each column's maximum.}
\endgroup
\end{table*}

%% file: results/roi_hit_table.tex
\begin{table*}[t]
\centering
\caption{\textbf{Annotated-region hits and answer accuracy.} Percentages are followed by case counts ($n/N$). Hit and Miss accuracy are conditioned on whether a coarse view returned by \Search{} overlaps an annotated region.}
\label{tab:roi-coverage}
\begingroup
\fontsize{9}{10.5}\selectfont
\setlength{\tabcolsep}{3pt}
\begin{tabular*}{\textwidth}{@{\extracolsep{\fill}}lr*{4}{r}@{}}
\toprule
\multirow{2}{*}{Eligible subset} & \multirow{2}{*}{$n$} & \multicolumn{2}{c}{Annotated-region hit rate} & \multicolumn{2}{c}{Answer accuracy}\\
\cmidrule(lr){3-4}\cmidrule(lr){5-6}
& & Any \Search{} view & At least one crop & \Search{} Hit & \Search{} Miss\\
\midrule
\multicolumn{6}{@{}l}{\emph{WholeSight}}\\
CAMELYON16 & 139 & 58.27 (81/139) & 33.09 (46/139) & 93.83 (76/81) & 48.28 (28/58)\\
CAMELYON17 micro/macro & 34 & 64.71 (22/34) & 35.29 (12/34) & 68.18 (15/22) & 16.67 (2/12)\\
BRACS & 386 & 53.11 (205/386) & 17.88 (69/386) & 50.73 (104/205) & 29.28 (53/181)\\
PANDA & 137 & 98.54 (135/137) & 96.35 (132/137) & 24.44 (33/135) & 0.00 (0/2)\\
\midrule
\multicolumn{6}{@{}l}{\emph{SFT}}\\
CAMELYON16 & 139 & 48.20 (67/139) & 18.71 (26/139) & 65.67 (44/67) & 44.44 (32/72)\\
CAMELYON17 micro/macro & 34 & 55.88 (19/34) & 5.88 (2/34) & 42.11 (8/19) & 13.33 (2/15)\\
BRACS & 386 & 50.00 (193/386) & 5.44 (21/386) & 30.05 (58/193) & 24.87 (48/193)\\
PANDA & 137 & 92.70 (127/137) & 42.34 (58/137) & 14.17 (18/127) & 20.00 (2/10)\\
\midrule
\multicolumn{6}{@{}l}{\emph{Original Qwen3.5-9B + WSI harness}}\\
CAMELYON16 & 139 & 46.04 (64/139) & 17.27 (24/139) & 64.06 (41/64) & 37.33 (28/75)\\
CAMELYON17 micro/macro & 34 & 47.06 (16/34) & 8.82 (3/34) & 43.75 (7/16) & 22.22 (4/18)\\
BRACS & 386 & 36.27 (140/386) & 2.59 (10/386) & 32.86 (46/140) & 23.17 (57/246)\\
PANDA & 137 & 91.24 (125/137) & 39.42 (54/137) & 15.20 (19/125) & 8.33 (1/12)\\
\bottomrule
\end{tabular*}
\par\vspace{2pt}
\parbox{\textwidth}{\fontsize{8}{9.5}\selectfont\raggedright
A hit requires positive-area intersection with a target annotation. Rates count cases with any hit; cases without a crop remain in the crop denominator. The WholeSight PANDA \Search{}-Miss group contains two cases.}
\endgroup
\end{table*}

%% file: results/roi_accuracy_ci_table.tex
\begin{table*}[t]
\centering\small
\caption{\textbf{Answer accuracy across the four ROI subsets with 95\% confidence intervals.} Accuracy is micro-averaged over the eligible cases in Table~\ref{tab:roi-coverage}; Hit and Miss refer to \Search{} overlap with the target annotations.}
\label{tab:roi-accuracy-ci}
\begin{tabular*}{\textwidth}{@{\extracolsep{\fill}}llrrr@{}}
\toprule
Model & Cases & Correct / total & Accuracy (\%) & 95\% CI (\%)\\
\midrule
\multirow{3}{*}{WholeSight} & All eligible & 311/696 & 44.68 & [41.24, 48.13]\\
& \Search{} Hit & 228/443 & 51.47 & [47.40, 55.53]\\
& \Search{} Miss & 83/253 & 32.81 & [27.27, 38.34]\\
\midrule
\multirow{3}{*}{SFT} & All eligible & 212/696 & 30.46 & [27.16, 33.76]\\
& \Search{} Hit & 128/406 & 31.53 & [27.34, 35.71]\\
& \Search{} Miss & 84/290 & 28.97 & [23.79, 34.14]\\
\midrule
\multirow{3}{*}{Original Qwen3.5-9B + WSI harness} & All eligible & 203/696 & 29.17 & [25.86, 32.47]\\
& \Search{} Hit & 113/345 & 32.75 & [28.12, 37.39]\\
& \Search{} Miss & 90/351 & 25.64 & [21.08, 30.20]\\
\bottomrule
\end{tabular*}
\par\smallskip
\parbox{\textwidth}{\footnotesize Intervals use the same stratified bootstrap calculation, fixing the number of eligible cases within each dataset and each reported group.}
\end{table*}

%% file: sections/appendix/interaction_examples.tex
\section{Interaction Examples}
\label{app:qualitative}

Figure~\ref{fig:trajectory-example} presents one test-time PANDA interaction in the main paper.
Here we show five additional visual summaries of WholeSight interactions on test WSIs
from the evaluation suite of 2,956 questions. The plates link $5\times$ coarse views to $20\times$
detailed observations and retain the recorded final answers. Their annotations summarize the
observations and actions. Each plate includes every crop observation in its episode;
the CAMELYON16 example contains five local inspections.

\begin{figure*}[!htp]
\centering
\includegraphics[width=\linewidth]{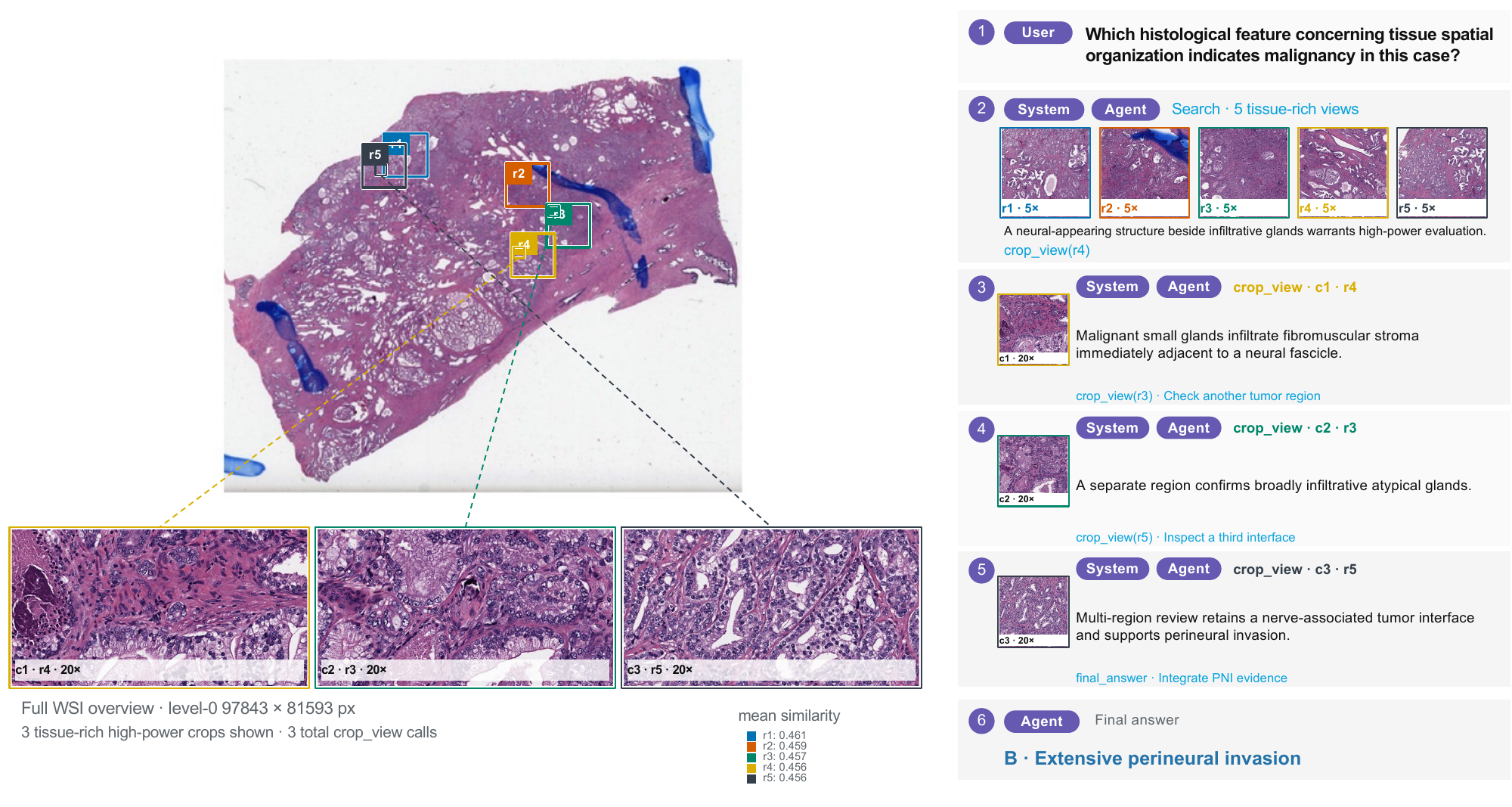}
\caption{\textbf{Inspection of the interface between a nerve and tumor (SlideBench).}
}
\label{fig:trajectory-v7-prostate-pni}
\end{figure*}

\begin{figure*}[!htp]
\centering
\includegraphics[width=\linewidth]{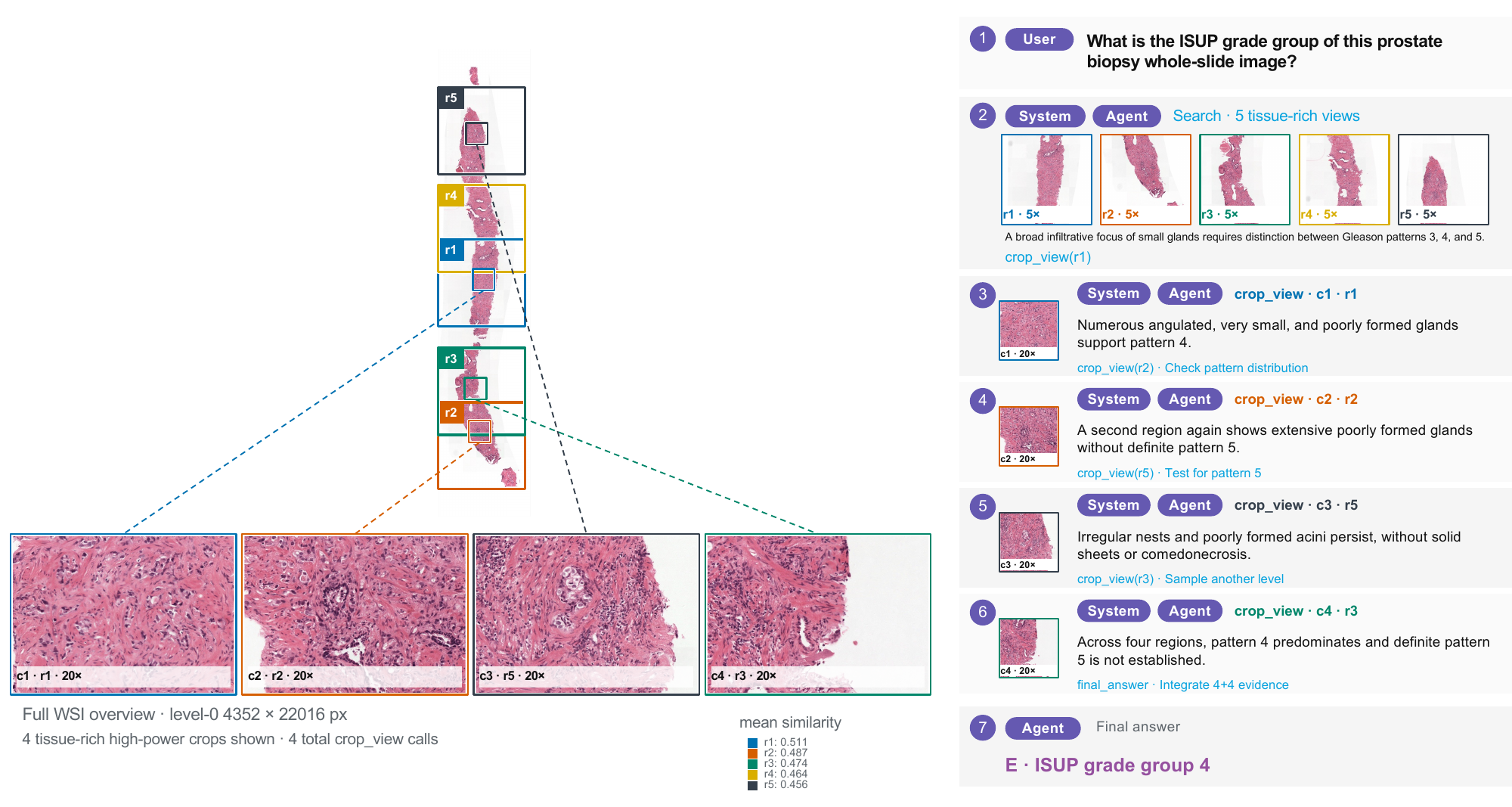}
\caption{\textbf{Comparison of glandular architecture (PANDA).}
}
\label{fig:trajectory-v7-panda}
\end{figure*}

\begin{figure*}[!htp]
\centering
\includegraphics[width=\linewidth]{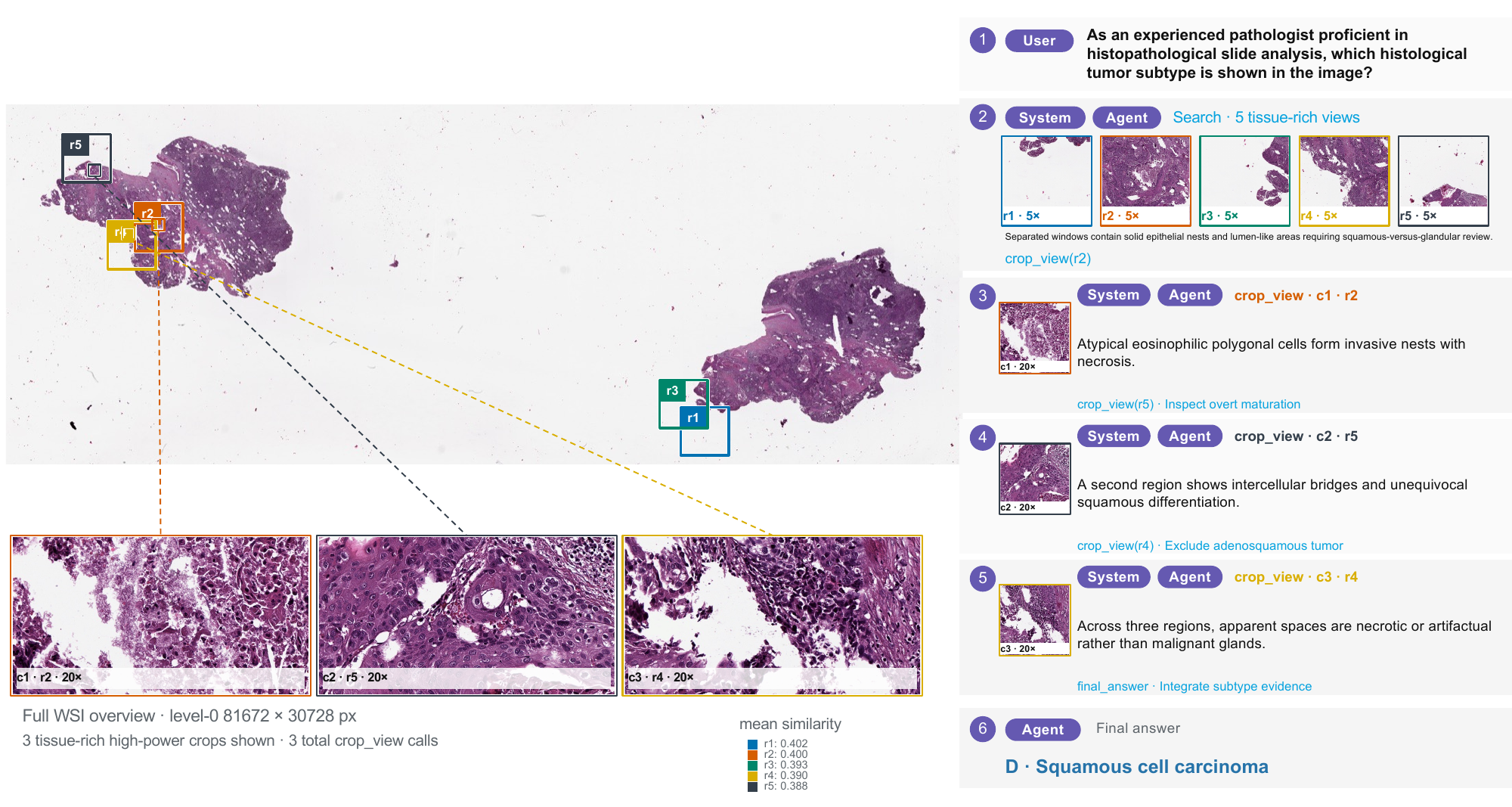}
\caption{\textbf{Assessment of squamous differentiation (CPTAC-LSCC).}
}
\label{fig:trajectory-v7-squamous}
\end{figure*}

\begin{figure*}[!htp]
\centering
\includegraphics[width=\linewidth]{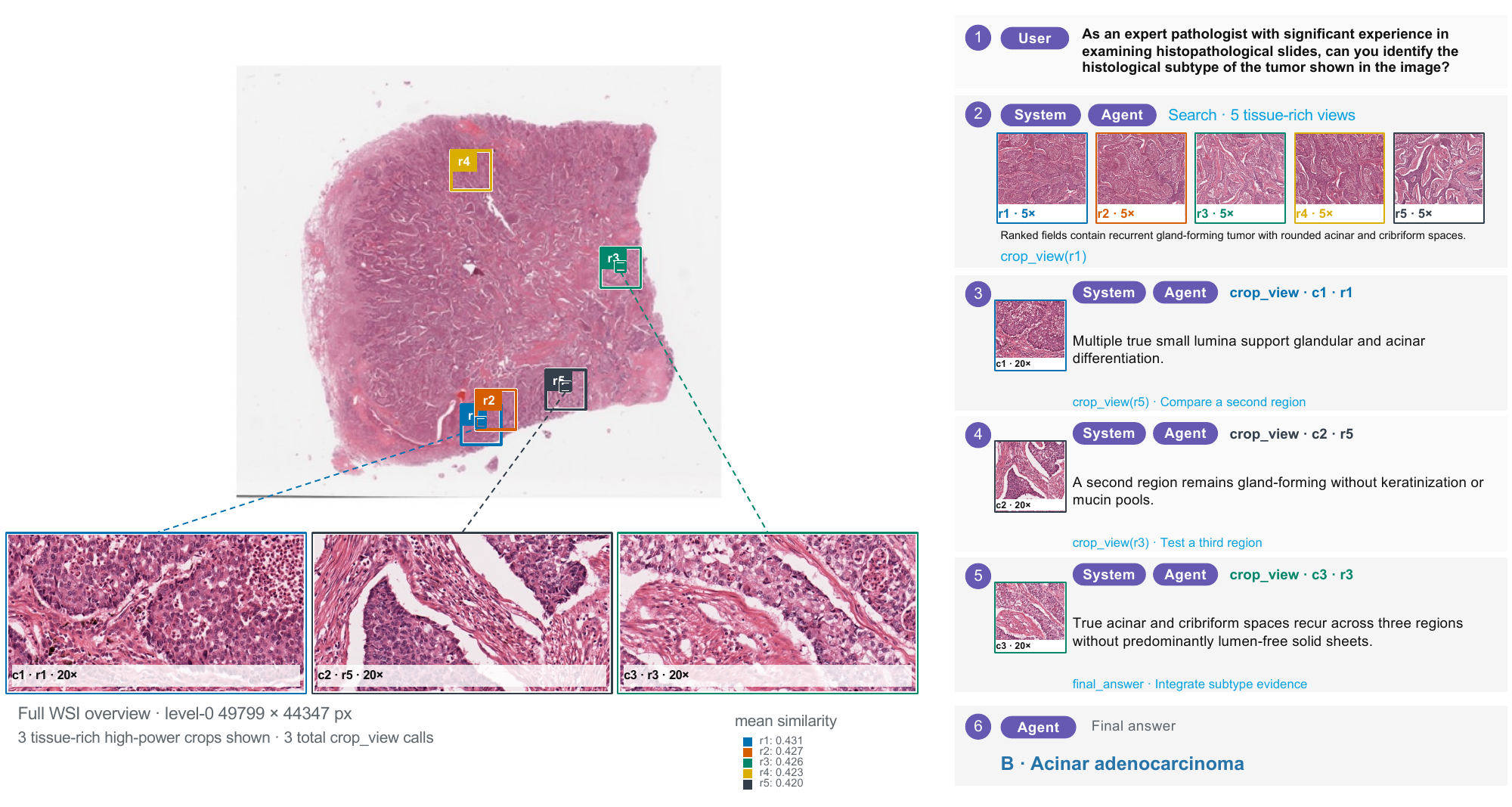}
\caption{\textbf{Assessment of gland formation (CPTAC-LUAD).}
}
\label{fig:trajectory-v7-acinar}
\end{figure*}

%% file: sections/appendix/prompt_interface.tex
\section{Prompt and Interface Reference}
\label{app:prompts}

This section explains the messages used for WSI interaction and training. The examples are formatted for readability while preserving the action names, fields, and output formats used by the system. The prompt templates and checker schemas are summarized below.

\subsection{Policy Prompt and User Task}

The default policy is asked to begin with regional search, review the returned coarse views, inspect local tissue when finer morphology is useful, and answer when the available evidence is sufficient. A compact version of the instructions is:

\begingroup\small
\begin{verbatim}
You are a pathology visual reasoning agent operating on a
whole-slide image.

1. Start with navigate_with_keep. Provide 1-8 pathology keywords
   derived from the question and request up to five candidate views.
2. Review the returned coarse views.
3. If finer morphology is useful, call crop_view with a returned
   view_id and a bounding box in that view.
4. You may inspect additional regions or answer from the evidence
   already available.
5. Use only returned view identifiers and observed tissue evidence.
6. For a choice question, place one allowed option label in <answer>.
\end{verbatim}
\endgroup

The first function corresponds to \Search{}, and \texttt{crop\_view} corresponds to \Crop{}. In the prompt, "candidate views" denotes the $5\times$ coarse views of candidate regions. The diagram's selected view identifier and bounding box correspond to the \texttt{view\_id} and \texttt{bbox\_2d} fields below. The policy can answer directly after \Search{} when the coarse views are sufficient; local inspection is optional.

For a choice question, the user message provides the case identifier, question, and answer options:

\begingroup\small
\begin{verbatim}
Case {case_id}
Question: {question}
Question kind: choice
Options:
A) {option_1}
B) {option_2}
...
Allowed option letters: A, B, ...
\end{verbatim}
\endgroup

Option labels extend beyond Z when needed. Open questions used during trajectory construction provide the question without a fixed option set.

\subsection{Tool Arguments and Observations}

Table~\ref{tab:prompt-tool-schema} gives the arguments visible to the model for the two actions.

\begin{table}[htbp]
\centering\small
\caption{\textbf{Search and Crop\_view function arguments.}}
\label{tab:prompt-tool-schema}
\begin{tabularx}{\linewidth}{m{0.22\linewidth}m{0.38\linewidth}Y}
\toprule
Tool & Arguments & Interpretation\\
\midrule
\Search{} & \texttt{keywords}: 1--8 strings; \texttt{max\_views}: integer 1--8 & The keywords describe tissue evidence to retrieve. We use five views by default.\\
\Crop{} & \texttt{view\_id}; \texttt{bbox\_2d}=\allowbreak$[x_0,y_0,x_1,y_1]$ & The view is one coarse view returned in the current episode. The box is expressed in that $1024\times1024$ view.\\
\bottomrule
\end{tabularx}
\end{table}

The runtime names are \texttt{navigate\_with\_keep} and \texttt{crop\_view}. A crop request is rendered in the model's function call format, for example:

\begingroup\small
\begin{verbatim}
<tool_call>
<function=crop_view>
<parameter=view_id>{returned_view_id}</parameter>
<parameter=bbox_2d>[x0, y0, x1, y1]</parameter>
</function>
</tool_call>
\end{verbatim}
\endgroup

A \Search{} observation records the query and ranked coarse views, including their identifiers and coordinates on the slide. A \Crop{} observation records the coarse view and location from which the tissue was read. Each returned image is inserted into the next model context alongside its observation record.

\subsection{Assistant Messages and SFT Supervision}

An assistant turn contains reasoning followed by a tool request or the terminal answer. The Qwen3.5 chat template renders reasoning inside a thinking block and tool calls in the structured representation above. SFT supervises the reasoning, tool requests, interpretation of returned observations, and terminal answer. Tool observations and returned images become input to later turns.

The same message order is used during online rollout. A \Search{} action may be followed by zero or more \Crop{} actions before the answer. Default evaluation uses the same interaction limits as training. In the call budget ablation, reaching the imposed limit restricts the next model turn to a terminal response.

\subsection{Trajectory Quality Checking}

The trajectory checker reads the question, reference answer, candidate answer, and the textual record of \Search{}/\Crop{} interactions. It assesses semantic support in this record without inspecting tissue images. It scores three aspects of the interaction:

\begin{table}[htbp]
\centering\small
\caption{\textbf{Trajectory quality rubric.}}
\label{tab:trajectory-rubric}
\begin{tabularx}{\linewidth}{m{0.22\linewidth}Y}
\toprule
Field & Meaning\\
\midrule
Correctness & Whether the final conclusion agrees with the reference answer\\
Completeness & Whether the response covers the information requested by the question\\
Grounding & Whether factual and visual claims are supported by the question and recorded observations\\
Unsupported claims & Material claims that are not supported by the available evidence\\
Explanation & A short comparison of the candidate answer, reference, and evidence\\
\bottomrule
\end{tabularx}
\end{table}

Correctness, completeness, and grounding use integer scores from 1 to 3. A concise answer can receive full completeness when the question does not require an explanation. The checker assesses whether the recorded text supports the answer and the stated reasons for further inspection. For structured choice questions, the final option label is also checked deterministically against the gold answer.

Tool validity is checked separately from semantic quality. These checks cover action order, call/observation pairing, view identifiers, bounding boxes, and the presence of returned images.

\subsection{Terminal Answers}

A terminal response uses a short reasoning block followed by the answer:

\begingroup\small
\begin{verbatim}
<think>
brief evidence synthesis
</think>
<answer>answer only</answer>
\end{verbatim}
\endgroup

For choice questions, the answer block contains one allowed option label. The evaluation parser checks the response format and then compares the predicted label with the gold label.

\subsection{Fixed Question Templates}

BRACS, CAMELYON16, and CAMELYON17 use fixed question and option templates. Dataset labels map directly to the corresponding answer choices.

\begin{table}[htbp]
\centering\small
\caption{\textbf{Fixed questions for BRACS, CAMELYON16, and CAMELYON17.}}
\label{tab:ood-prompt-templates}
\begin{tabularx}{\linewidth}{m{0.28\linewidth}m{0.32\linewidth}Y}
\toprule
Dataset & Question & Answer space\\
\midrule
BRACS & Which BRACS diagnostic category best describes this breast whole-slide image? & Normal; pathological benign lesion; UDH; FEA; ADH; DCIS; invasive carcinoma\\
CAMELYON16 & Does this axillary lymph node whole-slide image contain metastatic breast carcinoma? & No metastatic carcinoma; metastatic carcinoma\\
CAMELYON17 & What is the metastasis category in this axillary lymph node whole-slide image? & Negative; isolated tumor cells; micrometastasis; macrometastasis\\
\bottomrule
\end{tabularx}
\end{table}

\input{sections/appendix/G_prompt_templates_full}

%% file: sections/appendix/G_prompt_templates_full.tex
\subsection{Prompt Templates}
\label{app:prompt-templates-full}

The following condensed templates describe the policy instructions, trajectory collection format, and scoring criteria.

\subsubsection{Policy system prompt}

\begingroup\scriptsize
\begin{verbatim}
You are a pathology visual reasoning agent operating on a whole-slide image.

Use the provided tools to gather evidence from the slide.

1. Begin with navigate_with_keep. Generate 1-8 pathology keywords
   from the question and request up to five candidate views.
2. Review the returned coarse views.
3. When finer morphology is useful, call crop_view with a returned
   view_id and a bounding box in that view.
4. You may inspect more than one region, or answer directly if the
   current evidence is sufficient.
5. Base the final answer on the tissue evidence observed during the
   interaction.
6. For a choice question, return one allowed option label inside
   <answer>...</answer>.

Intermediate actions use the normal function-call format. A terminal
response uses:
<think>
brief evidence synthesis
</think>
<answer>answer only</answer>
\end{verbatim}
\endgroup

\subsubsection{Trajectory collection prompt}

Trajectory collection before SFT uses the same visual actions and records each step as a compact JSON object:

\begingroup\scriptsize
\begin{verbatim}
You are a pathology visual reasoning agent operating on a whole-slide image.

Return one JSON object:
{
  "thought": "brief evidence summary",
  "action": {
    "tool": "navigate_with_keep | crop_view | final_answer",
    "param": {}
  },
  "plan": ["next intended step"]
}

Interaction:
- Start with navigate_with_keep using 1-8 pathology keywords.
- Use crop_view with a returned view_id and bbox_2d when local detail
  is useful.
- You may inspect several returned views.
- Use final_answer when the available evidence is sufficient.
- For a choice question, the answer is one allowed option label.
\end{verbatim}
\endgroup

The JSON representation is used during SFT trajectory collection. During training and inference, the policy uses the function call format described above.

\subsubsection{User task and terminal message}

\begingroup\scriptsize
\begin{verbatim}
Case {case_id}
Question: {question}
Question kind: choice
Options:
A) {option_1}
B) {option_2}
...
Allowed option letters: A, B, ...
\end{verbatim}

\begin{verbatim}
No further tool calls are available. Answer using the evidence already
collected.

<think>
brief evidence synthesis
</think>
<answer>answer only</answer>
\end{verbatim}
\endgroup

\subsubsection{Trajectory quality checker}

The checker reads the question, reference, prediction, and the recorded interaction evidence. A compact version of the scoring prompt is:

\begingroup\scriptsize
\begin{verbatim}
Evaluate one pathology VQA answer.

Question:
{question}

Options:
{lettered_options_or_none}

Reference answer:
{reference_answer}

Candidate answer:
{prediction}

Recorded tool evidence:
{compact_json_evidence_log}

Score each item from 1 to 3:
- correctness: agreement with the reference answer
- completeness: whether the requested information is covered
- grounding: whether claims are supported by the question and
  recorded observations

Also list any material unsupported claims and give a short explanation.

A concise answer may be complete when the question only asks for a
label or short response. A crop is not required when the coarse
views already provide sufficient evidence.

Return JSON with:
correctness, completeness, grounding, unsupported_claims, explanation.
\end{verbatim}
\endgroup

For closed questions, the predicted option label is also checked directly against the gold label. The semantic checker is mainly used to assess the quality of the recorded trajectory and to evaluate open answers.

\subsubsection{Answer correctness checker}

Open answers can also be evaluated with a smaller correctness prompt:

\begingroup\scriptsize
\begin{verbatim}
Judge whether the candidate answer correctly answers the reference.

Question:
{question}

Reference answer:
{reference_answer}

Candidate answer:
{prediction}

Return:
- correctness: 3 for correct, 2 for mostly correct or an acceptable
  paraphrase, 1 for incorrect
- explanation: a short justification
\end{verbatim}
\endgroup

\subsubsection{Checker output schemas}

The trajectory quality checker's JSON output follows this schema:

\begingroup\scriptsize
\begin{verbatim}
{
  "type": "object",
  "additionalProperties": false,
  "required": [
    "correctness",
    "completeness",
    "grounding",
    "unsupported_claims",
    "explanation"
  ],
  "properties": {
    "correctness": {"type": "integer", "minimum": 1, "maximum": 3},
    "completeness": {"type": "integer", "minimum": 1, "maximum": 3},
    "grounding": {"type": "integer", "minimum": 1, "maximum": 3},
    "unsupported_claims": {
      "type": "array",
      "maxItems": 32,
      "items": {"type": "string"}
    },
    "explanation": {
      "type": "string",
      "minLength": 1,
      "maxLength": 4000
    }
  }
}
\end{verbatim}
\endgroup

The answer correctness checker uses a smaller schema:

\begingroup\scriptsize
\begin{verbatim}
{
  "type": "object",
  "additionalProperties": false,
  "required": ["correctness", "explanation"],
  "properties": {
    "correctness": {
      "type": "integer",
      "minimum": 1,
      "maximum": 3
    },
    "explanation": {
      "type": "string",
      "minLength": 1,
      "maxLength": 4000
    }
  }
}
\end{verbatim}
\endgroup

%% file: references.bib
@inproceedings{abmil,
  title = 	 {Attention-based Deep Multiple Instance Learning},
  author =       {Ilse, Maximilian and Tomczak, Jakub and Welling, Max},
  booktitle = 	 {Proceedings of the 35th International Conference on Machine Learning},
  pages = 	 {2127--2136},
  year = 	 {2018},
  editor = 	 {Dy, Jennifer and Krause, Andreas},
  volume = 	 {80},
  series = 	 {Proceedings of Machine Learning Research},
  month = 	 {10--15 Jul},
  publisher =    {PMLR},
  url = 	 {https://proceedings.mlr.press/v80/ilse18a.html}
}

@Article{clam,
author="Lu, Ming Y.
and Williamson, Drew F. K.
and Chen, Tiffany Y.
and Chen, Richard J.
and Barbieri, Matteo
and Mahmood, Faisal",
title="Data-efficient and weakly supervised computational pathology on whole-slide images",
journal="Nature Biomedical Engineering",
year="2021",
month="Jun",
day="01",
volume="5",
number="6",
pages="555--570",
issn="2157-846X",
doi="10.1038/s41551-020-00682-w",
url="https://doi.org/10.1038/s41551-020-00682-w"
}

@inproceedings{transmil,
 author = {Shao, Zhuchen and Bian, Hao and Chen, Yang and Wang, Yifeng and Zhang, Jian and Ji, Xiangyang and zhang, yongbing},
 booktitle = {Advances in Neural Information Processing Systems},
 editor = {M. Ranzato and A. Beygelzimer and Y. Dauphin and P.S. Liang and J. Wortman Vaughan},
 pages = {2136--2147},
 publisher = {Curran Associates, Inc.},
 title = {TransMIL: Transformer based Correlated Multiple Instance Learning for Whole Slide Image Classification},
 url = {https://proceedings.neurips.cc/paper_files/paper/2021/file/10c272d06794d3e5785d5e7c5356e9ff-Paper.pdf},
 volume = {34},
 year = {2021}
}

@InProceedings{hipt,
    author    = {Chen, Richard J. and Chen, Chengkuan and Li, Yicong and Chen, Tiffany Y. and Trister, Andrew D. and Krishnan, Rahul G. and Mahmood, Faisal},
    title     = {Scaling Vision Transformers to Gigapixel Images via Hierarchical Self-Supervised Learning},
    booktitle = {Proceedings of the IEEE/CVF Conference on Computer Vision and Pattern Recognition (CVPR)},
    month     = {June},
    year      = {2022},
    pages     = {16144-16155}
}

@article{uni,
  title={Towards a general-purpose foundation model for computational pathology},
  author={Chen, Richard J and Ding, Tong and Lu, Ming Y and Williamson, Drew FK and Jaume, Guillaume and Song, Andrew H and Chen, Bowen and Zhang, Andrew and Shao, Daniel and Shaban, Muhammad and others},
  journal={Nature medicine},
  volume={30},
  number={3},
  pages={850--862},
  year={2024},
  publisher={Nature Publishing Group US New York}
}

@Article{virchow,
author="Vorontsov, Eugene
and Bozkurt, Alican
and Casson, Adam
and Shaikovski, George
and Zelechowski, Michal
and Severson, Kristen
and Zimmermann, Eric
and Hall, James
and Tenenholtz, Neil
and Fusi, Nicolo
and Yang, Ellen
and Mathieu, Philippe
and van Eck, Alexander
and Lee, Donghun
and Viret, Julian
and Robert, Eric
and Wang, Yi Kan
and Kunz, Jeremy D.
and Lee, Matthew C. H.
and Bernhard, Jan H.
and Godrich, Ran A.
and Oakley, Gerard
and Millar, Ewan
and Hanna, Matthew
and Wen, Hannah
and Retamero, Juan A.
and Moye, William A.
and Yousfi, Razik
and Kanan, Christopher
and Klimstra, David S.
and Rothrock, Brandon
and Liu, Siqi
and Fuchs, Thomas J.",
title="A foundation model for clinical-grade computational pathology and rare cancers detection",
journal="Nature Medicine",
year="2024",
month="Oct",
day="01",
volume="30",
number="10",
pages="2924--2935",
issn="1546-170X",
doi="10.1038/s41591-024-03141-0",
url="https://doi.org/10.1038/s41591-024-03141-0"
}

@Article{provgigapath,
author="Xu, Hanwen
and Usuyama, Naoto
and Bagga, Jaspreet
and Zhang, Sheng
and Rao, Rajesh
and Naumann, Tristan
and Wong, Cliff
and Gero, Zelalem
and Gonz{\'a}lez, Javier
and Gu, Yu
and Xu, Yanbo
and Wei, Mu
and Wang, Wenhui
and Ma, Shuming
and Wei, Furu
and Yang, Jianwei
and Li, Chunyuan
and Gao, Jianfeng
and Rosemon, Jaylen
and Bower, Tucker
and Lee, Soohee
and Weerasinghe, Roshanthi
and Wright, Bill J.
and Robicsek, Ari
and Piening, Brian
and Bifulco, Carlo
and Wang, Sheng
and Poon, Hoifung",
title="A whole-slide foundation model for digital pathology from real-world data",
journal="Nature",
year="2024",
month="Jun",
day="01",
volume="630",
number="8015",
pages="181--188",
issn="1476-4687",
doi="10.1038/s41586-024-07441-w",
url="https://doi.org/10.1038/s41586-024-07441-w"
}

@Article{plip,
author="Huang, Zhi
and Bianchi, Federico
and Yuksekgonul, Mert
and Montine, Thomas J.
and Zou, James",
title="A visual--language foundation model for pathology image analysis using medical Twitter",
journal="Nature Medicine",
year="2023",
month="Sep",
day="01",
volume="29",
number="9",
pages="2307--2316",
issn="1546-170X",
doi="10.1038/s41591-023-02504-3",
url="https://doi.org/10.1038/s41591-023-02504-3"
}

@Article{conch,
author="Lu, Ming Y.
and Chen, Bowen
and Williamson, Drew F. K.
and Chen, Richard J.
and Liang, Ivy
and Ding, Tong
and Jaume, Guillaume
and Odintsov, Igor
and Le, Long Phi
and Gerber, Georg
and Parwani, Anil V.
and Zhang, Andrew
and Mahmood, Faisal",
title="A visual-language foundation model for computational pathology",
journal="Nature Medicine",
year="2024",
month="Mar",
day="01",
volume="30",
number="3",
pages="863--874",
issn="1546-170X",
doi="10.1038/s41591-024-02856-4",
url="https://doi.org/10.1038/s41591-024-02856-4"
}

@article{keep,
  title={Knowledge-enhanced pretraining for vision-language pathology foundation model on cancer diagnosis},
  author={Zhou, Xiao and Sun, Luoyi and He, Dexuan and Guan, Wenbin and Wang, Ge and Wang, Ruifen and Wang, Lifeng and Yuan, Xiaojun and Sun, Xin and Zhang, Ya and others},
  journal={Cancer Cell},
  volume={44},
  number={4},
  pages={777--791},
  year={2026},
  publisher={Elsevier},
  month = {Apr},
  doi = {10.1016/j.ccell.2026.01.019},
  url = {http://dx.doi.org/10.1016/j.ccell.2026.01.019},
  issn = {1535-6108},
}

@Article{titan,
author="Ding, Tong
and Wagner, Sophia J.
and Song, Andrew H.
and Chen, Richard J.
and Lu, Ming Y.
and Zhang, Andrew
and Vaidya, Anurag J.
and Jaume, Guillaume
and Shaban, Muhammad
and Kim, Ahrong
and Williamson, Drew F. K.
and Robertson, Harry
and Chen, Bowen
and Almagro-P{\'e}rez, Cristina
and Doucet, Paul
and Sahai, Sharifa
and Chen, Chengkuan
and Chen, Christina S.
and Komura, Daisuke
and Kawabe, Akihiro
and Ochi, Mieko
and Sato, Shinya
and Yokose, Tomoyuki
and Miyagi, Yohei
and Ishikawa, Shumpei
and Gerber, Georg
and Peng, Tingying
and Le, Long Phi
and Mahmood, Faisal",
title="A multimodal whole-slide foundation model for pathology",
journal="Nature Medicine",
year="2025",
month="Nov",
day="01",
volume="31",
number="11",
pages="3749--3761",
issn="1546-170X",
doi="10.1038/s41591-025-03982-3",
url="https://doi.org/10.1038/s41591-025-03982-3"
}

@Article{pathchat,
author="Lu, Ming Y.
and Chen, Bowen
and Williamson, Drew F. K.
and Chen, Richard J.
and Zhao, Melissa
and Chow, Aaron K.
and Ikemura, Kenji
and Kim, Ahrong
and Pouli, Dimitra
and Patel, Ankush
and Soliman, Amr
and Chen, Chengkuan
and Ding, Tong
and Wang, Judy J.
and Gerber, Georg
and Liang, Ivy
and Le, Long Phi
and Parwani, Anil V.
and Weishaupt, Luca L.
and Mahmood, Faisal",
title="A multimodal generative AI copilot for human pathology",
journal="Nature",
year="2024",
month="Oct",
day="01",
volume="634",
number="8033",
pages="466--473",
issn="1476-4687",
doi="10.1038/s41586-024-07618-3",
url="https://doi.org/10.1038/s41586-024-07618-3"
}

@InProceedings{quiltllava,
    author    = {Seyfioglu, Mehmet Saygin and Ikezogwo, Wisdom O. and Ghezloo, Fatemeh and Krishna, Ranjay and Shapiro, Linda},
    title     = {Quilt-LLaVA: Visual Instruction Tuning by Extracting Localized Narratives from Open-Source Histopathology Videos},
    booktitle = {Proceedings of the IEEE/CVF Conference on Computer Vision and Pattern Recognition (CVPR)},
    month     = {June},
    year      = {2024},
    pages     = {13183-13192}
}

@inproceedings{quilt1m,
 author = {Ikezogwo, Wisdom and Seyfioglu, Saygin and Ghezloo, Fatemeh and Geva, Dylan and Sheikh Mohammed, Fatwir and Anand, Pavan Kumar and Krishna, Ranjay and Shapiro, Linda},
 booktitle = {Advances in Neural Information Processing Systems},
 doi = {10.52202/075280-1654},
 editor = {A. Oh and T. Naumann and A. Globerson and K. Saenko and M. Hardt and S. Levine},
 pages = {37995--38017},
 publisher = {Curran Associates, Inc.},
 title = {Quilt-1M: One Million Image-Text Pairs for Histopathology},
 url = {https://proceedings.neurips.cc/paper_files/paper/2023/file/775ec578876fa6812c062644964b9870-Paper-Datasets_and_Benchmarks.pdf},
 volume = {36},
 year = {2023}
}

@InProceedings{slidechat,
    author    = {Chen, Ying and Wang, Guoan and Ji, Yuanfeng and Li, Yanjun and Ye, Jin and Li, Tianbin and Hu, Ming and Yu, Rongshan and Qiao, Yu and He, Junjun},
    title     = {SlideChat: A Large Vision-Language Assistant for Whole-Slide Pathology Image Understanding},
    booktitle = {Proceedings of the IEEE/CVF Conference on Computer Vision and Pattern Recognition (CVPR)},
    month     = {June},
    year      = {2025},
    pages     = {5134-5143}
}

@InProceedings{wsillava,
    author    = {Liang, Yuci and Lyu, Xinheng and Chen, Wenting and Ding, Meidan and Zhang, Jipeng and He, Xiangjian and Wu, Song and Xing, Xiaohan and Yang, Sen and Wang, Xiyue and Shen, Linlin},
    title     = {WSI-LLaVA: A Multimodal Large Language Model for Whole Slide Image},
    booktitle = {Proceedings of the IEEE/CVF International Conference on Computer Vision (ICCV)},
    month     = {October},
    year      = {2025},
    pages     = {22718-22727}
}

@InProceedings{histoselect,
    author    = {Huang, Wentao and Lyu, Weimin and Lou, Peiliang and Hu, Qingqiao and Hu, Xiaoling and Abousamra, Shahira and Han, Wenchao and Guo, Ruifeng and Zhou, Jiawei and Chen, Chao and Wang, Chen},
    title     = {Act Like a Pathologist: Tissue-Aware Whole Slide Image Reasoning},
    booktitle = {Proceedings of the IEEE/CVF Conference on Computer Vision and Pattern Recognition (CVPR)},
    month     = {June},
    year      = {2026},
    pages     = {6972-6981}
}

@misc{giant,
        title={Navigating Gigapixel Pathology Images with Large Multimodal Models}, 
      author={Thomas A. Buckley and Kian R. Weihrauch and Katherine Latham and Andrew Z. Zhou and Padmini A. Manrai and Arjun K. Manrai},
      year={2026},
      eprint={2511.19652},
      archivePrefix={arXiv},
      primaryClass={cs.CV},
      url={https://arxiv.org/abs/2511.19652}, 
}

@inproceedings{pathagent,
  title={Toward Interpretable Analysis of Whole-slide Pathology Images via Large Language Model-based Agentic Reasoning},
  author={Jingyun Chen and Linghan Cai and Zhikang Wang and Yi Huang and Songhan Jiang and Shenjin Huang and Hongpeng Wang and Yongbing Zhang},
  booktitle={European Conference on Computer Vision},
  year={2026},
  organization={Springer}
}

@misc{pathnavigate,
   title={PathNavigate: A Training-Free Pathology Agent with Surprise-Guided Scan and Shared Slide Memory for Whole-Slide Image VQA}, 
      author={Chunze Yang and Qidong Liu and Wenjie Zhao and Yue Tang and Jiusong Ge and Di Zhang and Jiashuai Liu and Lei Wu and Junbo Lu and Ni Zhang and Xian Wu and Zeyu Gao and Chen Li},
      year={2026},
      eprint={2605.23559},
      archivePrefix={arXiv},
      primaryClass={cs.CV},
      url={https://arxiv.org/abs/2605.23559}, 
}

@inproceedings{cpathagent,
 author = {SUN, YUXUAN and Si, Yixuan and Zhu, Chenglu and Zhang, Kai and Shui, Zhongyi and Ding, Bowen and Lin, Tao and Yang, Lin},
 booktitle = {Advances in Neural Information Processing Systems},
 doi = {10.52202/085713-3404},
 editor = {D. Belgrave and C. Zhang and H. Lin and R. Pascanu and P. Koniusz and M. Ghassemi and N. Chen},
 pages = {101673--101731},
 publisher = {Curran Associates, Inc.},
 title = {CPathAgent: An Agent-based Foundation Model for Interpretable High-Resolution Pathology Image Analysis Mimicking Pathologists\textquotesingle  Diagnostic Logic},
 url = {https://proceedings.neurips.cc/paper_files/paper/2025/file/933b5d002cf251b3e854d586e55ac58c-Paper-Conference.pdf},
 volume = {38, Main Conference},
 year = {2025}
}

@article{pathologycot,
author="Wang, Sheng
and Wu, Ruiming
and Herndon, Charles
and Li, Songhao
and Liu, Yihang
and Koga, Shunsuke
and Xu, Xiaowei
and Elder, David E.
and Alex Miles, Jonathan
and Jin, Annie
and Hirai, Ikuko
and Dougher, Meaghan
and Shen, Jeanne
and Huang, Zhi",
title="Pathology-CoT: learning visual chain-of-thought agents from expert whole-slide image diagnosis behaviour",
journal="Nature Biomedical Engineering",
year="2026",
month="Jul",
day="24",
issn="2157-846X",
doi="10.1038/s41551-026-01739-y",
url="https://doi.org/10.1038/s41551-026-01739-y"
}

@misc{adaptivepath,
  title={Agentic Visual Reasoning in Whole-Slide Pathology Images via Active Perception}, 
      author={Jingyun Chen and Fengchun Liu and Linghan Cai and Songhan Jiang and Shenjin Huang and Hongpeng Wang and Lequan Yu and Yongbing Zhang},
      year={2026},
      eprint={2608.08648},
      archivePrefix={arXiv},
      primaryClass={cs.CV},
      url={https://arxiv.org/abs/2608.08648}, 
}

@misc{beacon,
title={Beyond Relevance: Bayesian Evidence Acquisition for Agentic Whole-Slide Image Reasoning}, 
      author={Bryan Wong and Xun Xu and Huazhu Fu and Nancy F. Chen and Mun Yong Yi},
      year={2026},
      eprint={2608.05757},
      archivePrefix={arXiv},
      primaryClass={cs.CV},
      url={https://arxiv.org/abs/2608.05757}, 
}

@article{pathor1,
 title={Patho-R1: A Multimodal Reinforcement Learning-Based Pathology Expert Reasoner}, 
 volume={40}, 
 ISSN={2159-5399}, 
 url={http://dx.doi.org/10.1609/aaai.v40i33.40071},
 DOI={10.1609/aaai.v40i33.40071}, 
 number={33}, 
 journal={Proceedings of the AAAI Conference on Artificial Intelligence},
 publisher={Association for the Advancement of Artificial Intelligence (AAAI)}, 
 author={Zhang, Wenchuan and Zhang, Penghao and Guo, Jingru and Cheng, Tao and Chen, Jie and Zhang, Shuwan and Zhang, Zhang and Yi, Yuhao and Bu, Hong}, 
 year={2026}, 
}

@misc{pathreasoner,
        title={PathReasoner-R1: Instilling Structured Reasoning into Pathology Vision-Language Model via Knowledge-Guided Policy Optimization}, 
      author={Songhan Jiang and Fengchun Liu and Ziyue Wang and Linghan Cai and Yongbing Zhang},
      year={2026},
      eprint={2601.21617},
      archivePrefix={arXiv},
      primaryClass={cs.CV},
      url={https://arxiv.org/abs/2601.21617}, 
}

@misc{pathscale,
  title={PathScale-R1: Cross-scale Reasoning for Pathological Image Analysis}, 
      author={Chi Phan and Tianyi Zhang and Yufeng Wu and Qiaochu Xue and Jiajie Zhang and Linghan Cai and Zeyu Liu and Sudong Wang and Yueming Jin and Dan Hu},
      year={2026},
      eprint={2607.23794},
      archivePrefix={arXiv},
      primaryClass={cs.CV},
      url={https://arxiv.org/abs/2607.23794}, 
}

@misc{react,
      title={ReAct: Synergizing Reasoning and Acting in Language Models}, 
      author={Shunyu Yao and Jeffrey Zhao and Dian Yu and Nan Du and Izhak Shafran and Karthik Narasimhan and Yuan Cao},
      year={2023},
      eprint={2210.03629},
      archivePrefix={arXiv},
      primaryClass={cs.CL},
      url={https://arxiv.org/abs/2210.03629}, 
}

@inproceedings{toolformer,
  author = {Schick, Timo and Dwivedi-Yu, Jane and Dessi, Roberto and Raileanu, Roberta and Lomeli, Maria and Hambro, Eric and Zettlemoyer, Luke and Cancedda, Nicola and Scialom, Thomas},
 booktitle = {Advances in Neural Information Processing Systems},
 doi = {10.52202/075280-2997},
 editor = {A. Oh and T. Naumann and A. Globerson and K. Saenko and M. Hardt and S. Levine},
 pages = {68539--68551},
 publisher = {Curran Associates, Inc.},
 title = {Toolformer: Language Models Can Teach Themselves to Use Tools},
 url = {https://proceedings.neurips.cc/paper_files/paper/2023/file/d842425e4bf79ba039352da0f658a906-Paper-Conference.pdf},
 volume = {36},
 year = {2023}
}

@misc{searchr1,
      title={Search-R1: Training LLMs to Reason and Leverage Search Engines with Reinforcement Learning}, 
      author={Bowen Jin and Hansi Zeng and Zhenrui Yue and Jinsung Yoon and Sercan Arik and Dong Wang and Hamed Zamani and Jiawei Han},
      year={2025},
      eprint={2503.09516},
      archivePrefix={arXiv},
      primaryClass={cs.CL},
      url={https://arxiv.org/abs/2503.09516}, 
}

@inproceedings{retool,
 author = {Feng, Jiazhan and Huang, Shijue and Qu, Xingwei and Zhang, Ge and Qin, Yujia and Zhong, Baoquan and Jiang, Chengquan and Chi, Jinxin and Zhong, Wanjun},
 booktitle = {International Conference on Learning Representations},
 editor = {C. Vondrick and B. Hariharan and C. Raffel and L. Pinto and D. Yang and A. Faust},
 pages = {37909--37926},
 title = {ReTool: Reinforcement Learning for Strategic Tool Use in LLMs},
 url = {https://proceedings.iclr.cc/paper_files/paper/2026/file/4038c9208dfc22644c60ad39c24e5c53-Paper-Conference.pdf},
 volume = {2026},
 year = {2026}
}

@misc{vstar,
      title={V*: Guided Visual Search as a Core Mechanism in Multimodal LLMs}, 
      author={Penghao Wu and Saining Xie},
      year={2023},
      eprint={2312.14135},
      archivePrefix={arXiv},
      primaryClass={cs.CV},
      url={https://arxiv.org/abs/2312.14135}, 
}

@inproceedings{visualsketchpad,
   author = {Hu, Yushi and Shi, Weijia and Fu, Xingyu and Roth, Dan and Ostendorf, Mari and Zettlemoyer, Luke and Smith, Noah and Krishna, Ranjay},
 booktitle = {Advances in Neural Information Processing Systems},
 doi = {10.52202/079017-4423},
 editor = {A. Globerson and L. Mackey and D. Belgrave and A. Fan and U. Paquet and J. Tomczak and C. Zhang},
 pages = {139348--139379},
 publisher = {Curran Associates, Inc.},
 title = {Visual Sketchpad: Sketching as a Visual Chain of Thought for Multimodal Language Models},
 url = {https://proceedings.neurips.cc/paper_files/paper/2024/file/fb82011040977c7712409fbdb5456647-Paper-Conference.pdf},
 volume = {37},
 year = {2024}
}

@inproceedings{deepeyes,
  author = {Zheng, Ziwei and Yang, Minghao and Hong, Jack and Zhao, Chenxiao and Xu, Guohai and Yang, Le and Shen, Chao and XingYu},
 booktitle = {International Conference on Learning Representations},
 editor = {C. Vondrick and B. Hariharan and C. Raffel and L. Pinto and D. Yang and A. Faust},
 pages = {126775--126798},
 title = {DeepEyes: Incentivizing "Thinking with Images" via Reinforcement Learning},
 url = {https://proceedings.iclr.cc/paper_files/paper/2026/file/cdb347d7516d52a9280ea9d6708911f6-Paper-Conference.pdf},
 volume = {2026},
 year = {2026}
}

@inproceedings{pixelreasoner,
 author = {Su, Alex and Wang, Haozhe and Ren, Weiming and Lin, Fangzhen and Chen, Wenhu},
 booktitle = {Advances in Neural Information Processing Systems},
 doi = {10.52202/085713-0280},
 editor = {D. Belgrave and C. Zhang and H. Lin and R. Pascanu and P. Koniusz and M. Ghassemi and N. Chen},
 pages = {8222--8251},
 publisher = {Curran Associates, Inc.},
 title = {Pixel Reasoner: Incentivizing Pixel Space Reasoning via Curiosity-Driven Reinforcement Learning},
 url = {https://proceedings.neurips.cc/paper_files/paper/2025/file/0c38f54740062529aa4117a04b583f3c-Paper-Conference.pdf},
 volume = {38, Main Conference},
 year = {2025}
}

@misc{openthinkimg,
title={OpenThinkIMG: Learning to Think with Images via Visual Tool Reinforcement Learning}, 
      author={Zhaochen Su and Linjie Li and Mingyang Song and Yunzhuo Hao and Zhengyuan Yang and Jun Zhang and Guanjie Chen and Jiawei Gu and Juntao Li and Xiaoye Qu and Yu Cheng},
      year={2025},
      eprint={2505.08617},
      archivePrefix={arXiv},
      primaryClass={cs.CV},
      url={https://arxiv.org/abs/2505.08617}, 
}

@misc{visualarft,
  title={Visual Agentic Reinforcement Fine-Tuning}, 
      author={Ziyu Liu and Yuhang Zang and Yushan Zou and Zijian Liang and Xiaoyi Dong and Yuhang Cao and Haodong Duan and Dahua Lin and Jiaqi Wang},
      year={2025},
      eprint={2505.14246},
      archivePrefix={arXiv},
      primaryClass={cs.CV},
      url={https://arxiv.org/abs/2505.14246}, 
}

@misc{medvistagym,
    title={MEDVISTAGYM: A Scalable Training Environment for Thinking with Medical Images via Tool-Integrated Reinforcement Learning}, 
      author={Meng Lu and Yuxing Lu and Yuchen Zhuang and Megan Mullins and Yang Xie and Guanghua Xiao and Charles Fleming and Wenqi Shi and Xuan Wang},
      year={2026},
      eprint={2601.07107},
      archivePrefix={arXiv},
      primaryClass={cs.CV},
      url={https://arxiv.org/abs/2601.07107}, 
}

@inproceedings{dapo,
author = {Yu, Qiying and Zhang, Zheng and Zhu, Ruofei and Yuan, Yufeng and Zuo, Xiaochen and Yue, Yu and Dai, Weinan and Fan, Tiantian and Liu, Gaohong and liu, juncai and Liu, LingJun and Liu, Xin and Lin, Haibin and Lin, Zhiqi and Ma, Bole and Sheng, Guangming and Tong, Yuxuan and Zhang, Chi and Zhang, Mofan and Zhang, Ru and Zhang, Wang and Zhu, Hang and Zhu, Jinhua and Chen, Jiaze and Chen, Jiangjie and Wang, Chengyi and Yu, Hongli and Song, Yuxuan and Wei, Xiangpeng and Zhou, Hao and Liu, Jingjing and Ma, Wei-Ying and Zhang, Ya-Qin and Yan, Lin and Wu, Yonghui and Wang, Mingxuan},
 booktitle = {Advances in Neural Information Processing Systems},
 doi = {10.52202/085713-3775},
 editor = {D. Belgrave and C. Zhang and H. Lin and R. Pascanu and P. Koniusz and M. Ghassemi and N. Chen},
 pages = {113222--113244},
 publisher = {Curran Associates, Inc.},
 title = {DAPO: An Open-Source LLM Reinforcement Learning System at Scale},
 url = {https://proceedings.neurips.cc/paper_files/paper/2025/file/a4277440d50f1f15d2cb4c14f7e0c0d2-Paper-Conference.pdf},
 volume = {38, Main Conference},
 year = {2025}
}

@inproceedings{llava,
 author = {Liu, Haotian and Li, Chunyuan and Wu, Qingyang and Lee, Yong Jae},
 booktitle = {Advances in Neural Information Processing Systems},
 doi = {10.52202/075280-1516},
 editor = {A. Oh and T. Naumann and A. Globerson and K. Saenko and M. Hardt and S. Levine},
 pages = {34892--34916},
 publisher = {Curran Associates, Inc.},
 title = {Visual Instruction Tuning},
 url = {https://proceedings.neurips.cc/paper_files/paper/2023/file/6dcf277ea32ce3288914faf369fe6de0-Paper-Conference.pdf},
 volume = {36},
 year = {2023}
}

@misc{qwen35,
 title  = {{Qwen3.5}: Towards Native Multimodal Agents},
    author = {{Qwen Team}},
    month  = {February},
    year   = {2026},
    url    = {https://qwen.ai/blog?id=qwen3.5}
}

@inproceedings{pathgen,
 author = {Sun, Yuxuan and Zhang, Yunlong and Si, Yixuan and Zhu, Chenglu and Zhang, Kai and Shui, Zhongyi and Li, Jingxiong and Gong, Xuan and LYU, XINHENG and Lin, Tao and Yang, Lin},
 booktitle = {International Conference on Learning Representations},
 editor = {Y. Yue and A. Garg and N. Peng and F. Sha and R. Yu},
 pages = {94611--94653},
 title = {PathGen-1.6M: 1.6 Million Pathology Image-text Pairs Generation through Multi-agent Collaboration},
 url = {https://proceedings.iclr.cc/paper_files/paper/2025/file/ebf8764ecf0688cdd9fe1e5a9c525d0d-Paper-Conference.pdf},
 volume = {2025},
 year = {2025}
}

@InProceedings{wsi_vqa,
author="Chen, Pingyi
and Zhu, Chenglu
and Zheng, Sunyi
and Li, Honglin
and Yang, Lin",
editor="Leonardis, Ale{\v{s}}
and Ricci, Elisa
and Roth, Stefan
and Russakovsky, Olga
and Sattler, Torsten
and Varol, G{\"u}l",
title="WSI-VQA: Interpreting Whole Slide Images by Generative Visual Question Answering",
booktitle="Computer Vision -- ECCV 2024",
year="2025",
publisher="Springer Nature Switzerland",
address="Cham",
pages="401--417",
isbn="978-3-031-72764-1"
}

@misc{pathagentbench,
  title={EviPathBench: Benchmarking Evidence Acquisition and Reasoning in Vision-Language Models for Whole-Slide Pathology}, 
      author={Dankai Liao and Tianyi Zhang and Yufeng Wu and Xinyue Zhang and Qiaochu Xue and Zeyu Liu and Dachun Zhao and Linghan Cai and Yueming Jin},
      year={2026},
      eprint={2607.19261},
      archivePrefix={arXiv},
      primaryClass={cs.CV},
      url={https://arxiv.org/abs/2607.19261}, 
}

@misc{pathchatplus,
 title={Evidence-based diagnostic reasoning with multi-agent copilot for human pathology}, 
      author={Luca L. Weishaupt and Chengkuan Chen and Drew F. K. Williamson and Richard J. Chen and Guillaume Jaume and Tong Ding and Bowen Chen and Anurag Vaidya and Long Phi Le and Guillaume Jaume and Ming Y. Lu and Faisal Mahmood},
      year={2026},
      eprint={2506.20964},
      archivePrefix={arXiv},
      primaryClass={cs.CV},
      url={https://arxiv.org/abs/2506.20964}, 
}

@article{bracs, 
title={BRACS: A Dataset for BReAst Carcinoma Subtyping in H\&E Histology Images}, 
volume={2022}, 
ISSN={1758-0463}, 
url={http://dx.doi.org/10.1093/database/baac093}, 
DOI={10.1093/database/baac093}, 
journal={Database}, 
publisher={Oxford University Press (OUP)}, 
author={Brancati, Nadia and Anniciello, Anna Maria and Pati, Pushpak and Riccio, Daniel and Scognamiglio, Giosu{\`e} and Jaume, Guillaume and De Pietro, Giuseppe and Di Bonito, Maurizio and Foncubierta, Antonio and Botti, Gerardo and Gabrani, Maria and Feroce, Florinda and Frucci, Maria}, 
year={2022},
}

@article{camelyon,
  title={1399 H\&E-stained sentinel lymph node sections of breast cancer patients: the CAMELYON dataset}, 
  volume={7}, 
  ISSN={2047-217X}, 
  url={http://dx.doi.org/10.1093/gigascience/giy065}, 
  DOI={10.1093/gigascience/giy065}, 
  number={6}, 
  journal={GigaScience}, 
  publisher={Oxford University Press (OUP)}, 
  author={Litjens, Geert and Bandi, Peter and Ehteshami Bejnordi, Babak and Geessink, Oscar and Balkenhol, Maschenka and Bult, Peter and Halilovic, Altuna and Hermsen, Meyke and van de Loo, Rob and Vogels, Rob and Manson, Quirine F and Stathonikos, Nikolas and Baidoshvili, Alexi and van Diest, Paul and Wauters, Carla and van Dijk, Marcory and van der Laak, Jeroen}, 
  year={2018}, 
  }

@article{camelyon17,
  title={From Detection of Individual Metastases to Classification of Lymph Node Status at the Patient Level: The CAMELYON17 Challenge}, 
  volume={38}, 
  ISSN={1558-254X}, 
  url={http://dx.doi.org/10.1109/TMI.2018.2867350}, 
  DOI={10.1109/tmi.2018.2867350}, 
  number={2}, 
  journal={IEEE Transactions on Medical Imaging}, 
  publisher={Institute of Electrical and Electronics Engineers (IEEE)}, 
  author={Bandi, Peter and Geessink, Oscar and Manson, Quirine and Van Dijk, Marcory and Balkenhol, Maschenka and Hermsen, Meyke and Ehteshami Bejnordi, Babak and Lee, Byungjae and Paeng, Kyunghyun and Zhong, Aoxiao and Li, Quanzheng and Zanjani, Farhad Ghazvinian and Zinger, Svitlana and Fukuta, Keisuke and Komura, Daisuke and Ovtcharov, Vlado and Cheng, Shenghua and Zeng, Shaoqun and Thagaard, Jeppe and Dahl, Anders B. and Lin, Huangjing and Chen, Hao and Jacobsson, Ludwig and Hedlund, Martin and cetin, Melih and Halici, Eren and Jackson, Hunter and Chen, Richard and Both, Fabian and Franke, Jorg and Kusters-Vandevelde, Heidi and Vreuls, Willem and Bult, Peter and van Ginneken, Bram and van der Laak, Jeroen and Litjens, Geert}, 
  year={2019}
  }

@article{gtex,
  title={A novel approach to high-quality postmortem tissue procurement: the GTEx project},
  author={Carithers, Latarsha J and Ardlie, Kristin and Barcus, Mary and Branton, Philip A and Britton, Angela and Buia, Stephen A and Compton, Carolyn C and DeLuca, David S and Peter-Demchok, Joanne and Gelfand, Ellen T and others},
  journal={Biopreservation and biobanking},
  volume={13},
  number={5},
  pages={311--319},
  year={2015},
  publisher={SAGE Publications Sage CA: Los Angeles, CA}
}

@article{panda,
  title={Artificial intelligence for diagnosis and Gleason grading of prostate cancer: the PANDA challenge},
  author={Bulten, Wouter and Kartasalo, Kimmo and Chen, Po-Hsuan Cameron and Str{\"o}m, Peter and Pinckaers, Hans and Nagpal, Kunal and Cai, Yuannan and Steiner, David F and Van Boven, Hester and Vink, Robert and others},
  journal={Nature medicine},
  volume={28},
  number={1},
  pages={154--163},
  year={2022},
  publisher={Nature Publishing Group US New York}
}

@article{tcga,
  title={The cancer genome atlas pan-cancer analysis project},
  author={Weinstein, John N and Collisson, Eric A and Mills, Gordon B and Shaw, Kenna R and Ozenberger, Brad A and Ellrott, Kyle and Shmulevich, Ilya and Sander, Chris and Stuart, Joshua M},
  journal={Nature genetics},
  volume={45},
  number={10},
  pages={1113--1120},
  year={2013},
  publisher={Nature Publishing Group}
}

@inproceedings{medvr,
  author = {Jiang, Zheng and Guo, Heng and Fang, Chengyu and Xiao, Changchen and Hu, Xinyang and Sun, Lifeng and Xu, Minfeng},
 booktitle = {International Conference on Learning Representations},
 editor = {C. Vondrick and B. Hariharan and C. Raffel and L. Pinto and D. Yang and A. Faust},
 pages = {123025--123054},
 title = {MedVR: Annotation-Free Medical Visual Reasoning via Agentic Reinforcement Learning},
 url = {https://proceedings.iclr.cc/paper_files/paper/2026/file/c7f3c067c55ed888c1a5e1be77f3faa7-Paper-Conference.pdf},
 volume = {2026},
 year = {2026}
}

@inproceedings{deepeyesv2,
  author = {Hong, Jack and Zhao, Chenxiao and Zhu, ChengLIn and Lu, Weiheng and Xu, Guohai and XingYu},
 booktitle = {International Conference on Learning Representations},
 editor = {C. Vondrick and B. Hariharan and C. Raffel and L. Pinto and D. Yang and A. Faust},
 pages = {114851--114872},
 title = {DeepEyesV2: Toward Agentic Multimodal Model},
 url = {https://proceedings.iclr.cc/paper_files/paper/2026/file/badbef7d421640fb038399e9d7271b1c-Paper-Conference.pdf},
 volume = {2026},
 year = {2026}
}

@article{yang2024limits,
  title={The limits of fair medical imaging AI in real-world generalization},
  author={Yang, Yuzhe and Zhang, Haoran and Gichoya, Judy W. and Katabi, Dina and Ghassemi, Marzyeh},
  journal={Nature Medicine},
  volume={30},
  pages={2838--2848},
  year={2024},
  doi={10.1038/s41591-024-03113-4}
}
